# Hidden sub-type failures in conformal intrusion detection: Sub-type-max conformal triage with per-attack coverage guarantees for IoT networks

Alireza Mohammadi[a,*], Ali Yavari[b]

[a] *Independent Researcher*

[b] *Medical University of Vienna, Vienna, Austria*

Co-author e-mail: ali.yavari@meduniwien.ac.at

## Abstract

Machine-learning intrusion detection systems (IDSs) for the Internet of Things are increasingly paired with conformal prediction, which converts classifier scores into prediction sets with a distribution-free coverage guarantee and routes ambiguous traffic to human analysts. The established safeguard for rare attacks is class-conditional (Mondrian) calibration at the level of the attack family that the IDS reports. We show that this safeguard is insufficient. Attack families are mixtures of sub-types with very different difficulty, and a family-level guarantee is satisfied by the easy, abundant sub-types while the hard, rare ones fail silently. On CICIoMT2024, CICIoT2023 and Edge-IIoTset, after removing a capture-time artefact and other leakage sources, family-level Mondrian calibration attains its nominal 95% family coverage, yet the worst-covered attack sub-type is covered in only 0.01–0.66 of cases across three classifier families. We propose Sub-type-Max Conformal Prediction (SubMax-CP), a post-hoc calibration rule that computes a conformal threshold for every attack sub-type, assigns each family the most permissive threshold of its sub-types, and pools sub-types that are too rare to be calibrated individually. The IDS still predicts only families at run time. We prove that SubMax-CP guarantees $1 - \alpha$ coverage for every sub-type with at least $\lceil(1 - \alpha)/\alpha\rceil$ calibration samples. Across 216 experimental settings (three datasets, three classifiers, two non-conformity scores, four miscoverage levels, three seeds), SubMax-CP meets the per-sub-type target in 81–90% of settings, against 3–17% for family-level Mondrian calibration and 26–42% for clustered conformal prediction. At $\alpha = 0.05$ it raises the worst sub-type coverage to 0.93–0.95 while escalating 1.6–18.3% of flows; a bottom-up sub-type classifier reaches similar coverage only by escalating 28–100% of flows. SubMax-CP therefore turns conformal triage from an average-case into a per-attack guarantee at an operationally viable analyst workload.

[*] Corresponding author. E-mail address: malireza718@gmail.com

# 1. Introduction

Internet of Things (IoT), Internet of Medical Things (IoMT) and industrial IoT deployments expose large numbers of resource-constrained devices to a broad range of network attacks, and machine-learning intrusion detection systems (IDSs) trained on public benchmarks such as CICIoT2023 [1], CICIoMT2024 [2] and Edge-IIoTset [3] are the predominant research response. Reported accuracies on these benchmarks routinely approach 99%. Yet a deployed IDS is not judged by its average accuracy: every alert is consumed by a security operations centre (SOC) whose analysts must decide which alerts to trust, and both misclassifications and excessive alert volume carry direct operational cost [4,5]. An IDS that is to be trusted in operation must therefore state when it is uncertain and must do so with a guarantee that holds for each kind of attack it is expected to recognise.

Conformal prediction (CP) [6,7] provides precisely this kind of statement. Given a held-out calibration set, split CP turns the scores of any classifier into a prediction set that contains the true label with probability at least $1 - \alpha$, without assumptions on the model or the data distribution beyond exchangeability. In a triage workflow, a singleton set triggers an automated response, and an empty or multi-label set is escalated to an analyst. CP has accordingly been adopted for malware drift detection [8,9] and, more recently, for network intrusion detection with abstention [10,11]. Because the marginal guarantee of standard CP averages over classes, it is well known to fail on rare classes; the accepted remedy is class-conditional, or Mondrian, CP, which calibrates one threshold per class and guarantees coverage for each class separately [6,12]. Recent conformal detection studies adopt exactly this remedy and report that it restores the coverage of minority classes [10,11].

This paper shows that the class-conditional remedy, as it is used in intrusion detection, leaves a critical blind spot. IDS outputs are hierarchical: the label that drives the response is an attack *family* (e.g. reconnaissance, MQTT abuse, spoofing), but each family is a mixture of operationally distinct attack *sub-types* (e.g. port scans, ping sweeps and vulnerability scans), which differ by orders of magnitude in prevalence and in how well a classifier separates them. A family-level Mondrian guarantee is a statement about the mixture. It is therefore met by the abundant, easy sub-types while the rare, hard sub-types can be missed almost always, a form of the hidden stratification phenomenon documented in medical imaging [13]. We demonstrate that this is not a theoretical possibility but the norm on modern IoT benchmarks: with family-level Mondrian calibration at $\alpha = 0.05$, every dataset and every classifier we evaluate attains its nominal 95% family coverage, while the worst-covered attack sub-type is covered in as few as 0.8% of cases (Fig. 2). Malformed MQTT traffic in CICIoMT2024, for instance, is covered in 0.19 of cases, vulnerability scans in 0.49 and ping sweeps in 0.57. The guarantee that a SOC believes it has is thus void for exactly the attacks that are hardest to detect.

Two existing directions might be expected to close this gap, and neither does. Clustered conformal prediction [12], designed for many-class problems with scarce data per class, shares thresholds among classes with similar score distributions; applied to sub-types, it groups hard sub-types with easy ones and inherits the same failure. Calibrating a separate sub-type classifier and mapping its label sets to families (a bottom-up hierarchical construction) restores sub-type coverage, but only by escalating between 28% and 100% of all traffic, which defeats the purpose of automated triage. Recent hierarchical CP methods [14,15] return sets of nodes of variable granularity with marginal coverage guarantees; they do not target a fixed operational output with per-sub-type guarantees.

We close the gap with **Sub-type-Max Conformal Prediction (SubMax-CP)**. SubMax-CP retains the family classifier that the IDS already uses and changes only the calibration step. It computes a conformal threshold for each attack sub-type from the family score of that sub-type's own calibration samples, assigns each family the most permissive threshold among its sub-types, and pools sub-types whose calibration sample is too small for a finite conformal quantile. At run time the IDS predicts families only and never needs to infer the sub-type. The construction is simple, model-agnostic and computationally negligible, and it carries a finite-sample guarantee: every sub-type with at least $n_{min} = \lceil (1 - \alpha)/\alpha \rceil$ calibration samples is covered with probability at least $1 - \alpha$. The maximum over sub-types is a worst case over the groups that are compatible with a family, a conservative strategy that connects SubMax-CP to the literature on group-conditional coverage [16,17] and explains why the guarantee holds without any sub-type inference at test time.

The main contributions of this work are as follows:

(1) **Identification and quantification of hidden sub-type failure in conformal IDSs.** We provide the first systematic evidence that family-level class-conditional conformal guarantees, the standard remedy for rare classes, conceal severe under-coverage of attack sub-types. The failure recurs on three benchmarks, three classifier families (gradient boosting, randomised trees and neural networks), two non-conformity scores and four miscoverage levels.

(2) **SubMax-CP, a provably valid per-sub-type conformal triage rule.** We introduce a post-hoc calibration rule that guarantees $1 - \alpha$ coverage of the family-level prediction set for every sufficiently calibrated sub-type, prove the guarantee in finite samples, derive the minimum calibration size below which no non-trivial guarantee is possible, and resolve it with within-family pooling.

(3) **A comprehensive comparison against established class-wise conformal methods.** Over 216 settings, SubMax-CP meets the per-sub-type target in 81–90% of settings, compared with 3–17% for family-level Mondrian CP and 26–42% for clustered CP, and it achieves per-sub-type validity at 1.6–18.3% escalation, compared with 28–100% for the bottom-up sub-type construction. We further decompose escalation into empty and ambiguous sets and show that family-level calibration fails silently by emitting empty sets on hard sub-types, which SubMax-CP converts into correct decisions.

(4) **A leakage-controlled evaluation protocol and an analysis of the limits of the guarantee.** We remove a capture-clock artefact in the inter-arrival-time feature of the CIC benchmarks, together with processing constants, duplicates and train–test overlaps, and trace the artefact to the timestamp handling of the feature extractor. We quantify how train–test distribution shift and strict miscoverage levels bound what any conformal triage can deliver.

The remainder of the paper is organised as follows. Section 2 reviews related work. Section 3 formalises hierarchical conformal triage and shows why family-level guarantees do not transfer to sub-types. Section 4 presents SubMax-CP and its guarantee. Section 5 describes the datasets, the leakage controls and the experimental protocol. Section 6 reports the results, Section 7 compares them with published findings on the same benchmarks, Section 8 discusses implications, scope and future directions, and Section 9 concludes.

## 2. Related work

### *2.1. Machine-learning IDS benchmarks for IoT and their validity*

CICIoT2023 [1], CICIoMT2024 [2] and Edge-IIoTset [3] are among the most widely used benchmarks for IoT, IoMT and IIoT intrusion detection. CICIoT2023 and CICIoMT2024 were produced with the same feature-extraction pipeline of the Canadian Institute for Cybersecurity and provide tabular windows of packet statistics with labels for attack families and sub-types; Edge-IIoTset provides packet-level fields from a seven-layer IIoT test bed. Methodological work in security has long warned that machine-learning IDS results can be inflated by experimental bias, spurious correlations and unrealistic splits [4,18,19]. For the CIC IoT benchmarks specifically, several 2026 studies have shown that the feature named IAT (inter-arrival time) behaves as a capture-session or capture-time marker: Eltaief [20] reports that it acts as a capture-session field in CICIoMT2024 and that keeping it raises six-category macro-F1 from 0.79 to 0.93; Qasim and Lu [21] find that its large values separate the training and test intervals of each attack file; Aziz et al. [22] exclude it from CICIoT2023 because it tracks capture time; and Noura and Salman [23] rebuild the datasets from their packet captures and document that IAT multiplied by 20 or 10 yields the capture timestamp. These studies address the validity of point predictions. None of them addresses the reliability of uncertainty estimates, and none examines coverage at the level of attack sub-types. We build on their findings to construct a leakage-controlled evaluation (Section 5.2) and add a code-level explanation of the artefact.

### *2.2. Conformal prediction and class-conditional coverage*

Split (inductive) conformal prediction [6,24,25] calibrates a threshold on held-out non-conformity scores and yields marginal coverage guarantees. For classification, the least-ambiguous set-valued classifier (LAC) score [26] produces the smallest sets on average, while adaptive prediction sets (APS) [27] aim at more uniform conditional behaviour. Marginal coverage can conceal arbitrarily poor coverage on minority classes, which motivated class-conditional (Mondrian) CP [6]. When classes are many and samples per class are few, Mondrian CP becomes conservative; clustered CP [12] addresses this by clustering classes with similar score quantiles and sharing one threshold per cluster, and rank-calibrated class-wise CP (RC3P) [28] reduces set sizes while retaining class-wise coverage. A broader literature studies coverage conditional on groups: equalised coverage across protected groups [17], multivalid coverage over overlapping groups [29], conditional guarantees over function classes [30] and joint class- and covariate-conditional guarantees [31]. Barber et al. [16] establish the fundamental limits of distribution-free conditional inference; when group membership cannot be observed at test time, calibrating for the worst case over the compatible groups is the natural conservative strategy. These methods either condition on the output label or require group membership to be computable at test time. Our setting differs: the condition of interest (the sub-type) is finer than the output (the family) and is *latent* at test time, and the coverage requirement must hold for each fine group while the decision is taken at the coarse level.

### *2.3. Hierarchical conformal prediction*

Hierarchical CP methods exploit a label tree to trade specificity for confidence. Mortier et al. [14] construct prediction sets that are unions of internal nodes of the hierarchy with controlled representation complexity, and den Hengst et al. [15] return nodes at variable depth; both prove marginal coverage only. Both are designed to *back off* to coarser labels under uncertainty. Our operational output is fixed at the family level, and we use the hierarchy in the opposite direction: the finer level is used only during calibration, to make the coarse-level guarantee hold for every fine group.

### *2.4. Conformal prediction in security*

Conformal evaluation was introduced to security for detecting concept drift in malware classification [8,9]. For network intrusion detection, Li [10] proposes traffic-aware calibration with robustness to perturbation attacks and a per-class extension of the guarantee, and Althani [11] shows on imbalanced time-series anomaly detection that marginal CP hides minority-class under-coverage and recommends class-conditional calibration with abstention, listing hierarchical taxonomies as future work. These works stop at class-level guarantees. To the best of our knowledge, no prior study has shown that class-level guarantees are themselves insufficient for hierarchical attack taxonomies, nor proposed a calibration rule that certifies coverage for each attack sub-type while the IDS operates at the family level. Table 1 summarises the positioning of this work.

**Table 1.** Positioning of this work relative to representative prior studies. √ = addressed; – = not addressed; (√) = partially addressed.

| Study | IoT benchmarks used | Leakage control (IAT) | Calibrated uncertainty | Class-level guarantee | Sub-type-level guarantee | Analyst workload reported |
| --- | --- | --- | --- | --- | --- | --- |
| Eltaief [20] | CICIoT2023, CICIoMT2024 | √ | – | – | – | – |
| Qasim and Lu [21] | CICIoMT2024 (+ others) | √ | – | – | – | (√) false alarms |
| Aziz et al. [22] | CICIoT2023 | √ | – | – | – | – |
| Noura and Salman [23] | CICIoT2023, CICIoMT2024, CIC IIoT 2025 | √ (rebuilt) | – | – | – | – |
| Ding et al. [12] | – (vision) | – | √ | √ (clustered) | – | (√) set size |
| Shi et al. [28] | – (vision) | – | √ | √ | – | (√) set size |
| Li [10] | RT-IoT2022 (+ CIC-IDS-2018, HIKARI) | – | √ | √ | – | √ |
| Althani [11] | – (time series) | – | √ | √ (binary) | – | √ |
| Mortier et al. [14]; den Hengst et al. [15] | – (generic) | – | √ (marginal) | – | – | (√) set size |
| **This work** | **CICIoMT2024, CICIoT2023, Edge-IIoTset** | **√** | **√** | **√** | **√ (proved)** | **√ (decomposed)** |

## 3. Problem formulation

### *3.1. Hierarchical labels and conformal triage*

Let $x \in \mathscr{X}$ denote the feature vector of a network flow or traffic window. Each sample carries a fine label, its *sub-type* $s \in \mathscr{S}$, and a coarse label, its *family* $g = \pi(s) \in \mathscr{G}$, where $\pi: \mathscr{S} \to \mathscr{G}$ is the known taxonomy that maps every sub-type to exactly one family. The IDS is a probabilistic family classifier that outputs $\hat{p}(g \mid x)$ for every $g \in \mathscr{G}$; it is trained on data disjoint from the calibration set. Following the LAC construction [26], the non-conformity score of family $g$ for input $x$ is

$$S(x, g) = 1 - \hat{p}(g \mid x). \tag{1}$$

Given a threshold $\tau_g$ for every family, the prediction set and the triage decision are

$$C(x) = \{\, g \in \mathscr{G} : S(x, g) \leq \tau_g \,\}, \quad \text{action}(x) = \text{automate if } |C(x)| = 1, \text{ escalate otherwise.} \tag{2}$$

An empty set signals an input that no family explains at the required confidence (out of profile), and a set with two or more families signals ambiguity. Both are escalated to an analyst. The *escalation rate* is the fraction of flows with $|C(x)| \neq 1$ and quantifies analyst workload.

### *3.2. Coverage notions*

Let $(X, G, \Sigma)$ denote a test sample with family $G$ and sub-type $\Sigma$. We distinguish three coverage notions for the family-level set $C$:

$$\text{marginal: } \mathbb{P}\{\, G \in C(X) \,\} \geq 1 - \alpha; \tag{3}$$

$$\text{family-conditional: } \mathbb{P}\{\, G \in C(X) \mid G = g \,\} \geq 1 - \alpha \text{ for all } g \in \mathscr{G}; \tag{4}$$

$$\text{sub-type-conditional: } \mathbb{P}\{\, G \in C(X) \mid \Sigma = s \,\} \geq 1 - \alpha \text{ for all } s \in \mathscr{S}. \tag{5}$$

Split CP with one threshold for all families achieves (3); Mondrian CP with one threshold per family, computed from the calibration samples of that family, achieves (4) [6]. The requirement that matters for an IDS is (5): every attack sub-type that the system is expected to recognise should be routed correctly, or escalated, with the stated probability.

### *3.3. Why family-level guarantees do not transfer to sub-types*

Write $\mathrm{cov}(s) = \mathbb{P}\{ G \in C(X) \mid \Sigma = s \}$ and let $w_s = \mathbb{P}\{ \Sigma = s \mid G = \pi(s) \}$ be the within-family share of sub-type $s$. By the law of total probability,

$$\mathbb{P}\{ G \in C(X) \mid G = g \} = \Sigma_{s:\, \pi(s) = g}\; w_s \cdot \mathrm{cov}(s). \tag{6}$$

Family-conditional validity constrains only this weighted average. If a family contains a dominant sub-type with weight $w_s \geq 1 - \alpha$ that is covered almost surely, (4) holds for any coverage of the remaining sub-types, including zero. In a family-level Mondrian calibration, the threshold $\tau_g$ is the $\lceil (n_g + 1)(1 - \alpha) \rceil$-th order statistic of the pooled family scores, and it is therefore set by the score distribution of the abundant sub-types. A rare sub-type whose true-family probabilities are systematically lower has its scores in the upper tail of the pooled distribution and falls above $\tau_g$. In IoT benchmarks the within-family imbalance is extreme (e.g. 34 versus 3,841 calibration samples for ping sweeps and port scans in the CICIoMT2024 reconnaissance family; Section 6.2), and the condition is met routinely. Under family-level Mondrian calibration, misclassified samples of such sub-types frequently produce *empty* prediction sets, so that the failure is counted neither as a correct decision nor as an informative ambiguity.

## 4. Sub-type-Max Conformal Prediction (SubMax-CP)

### *4.1. Calibration rule*

Let $\mathcal{D}_{cal} = \{(x_i, g_i, s_i)\}_{i=1}^{n}$ be a calibration set with sub-type labels, disjoint from the training data of the family classifier. For each calibration sample, SubMax-CP computes the score of its *true* family, $S_i = S(x_i, g_i)$, and partitions the scores by sub-type: $\mathcal{S}_s = \{ S_i : s_i = s \}$, $n_s = |\mathcal{S}_s|$. For a sub-type with sufficient calibration data, the sub-type threshold is the standard split-conformal quantile

$$q_s = S_{(\lceil (n_s+1)(1-\alpha) \rceil)}(\mathcal{S}_s), \tag{7}$$

where $S_{(k)}(\mathcal{A})$ denotes the $k$-th smallest element of $\mathcal{A}$. The quantile index exceeds $n_s$, and the quantile is infinite, whenever $n_s < (1 - \alpha)/\alpha$. We therefore define the minimum calibration size

$$n_{min}(\alpha) = \lceil (1 - \alpha)/\alpha \rceil, \tag{8}$$

which equals 99, 39, 19 and 9 for $\alpha$ = 0.01, 0.025, 0.05 and 0.10, respectively. Sub-types of family $g$ with $n_s < n_{min}$ are pooled into a single group $\mathcal{R}_g$ with score set $\mathcal{S}_{\mathcal{R}_g} = \cup_{s \in \mathcal{R}_g} \mathcal{S}_s$; if $|\mathcal{S}_{\mathcal{R}_g}| \geq n_{min}$, the pool receives the threshold $q_{\mathcal{R}_g}$ computed as in (7), and otherwise it falls back to the family-level Mondrian threshold $q^{fam}_g$. The family threshold is the most permissive of its sub-type thresholds:

$$\tau_g = \max( \{ q_s : \pi(s) = g, n_s \geq n_{min} \} \cup \{ q_{\mathcal{R}_g} \} ), \tag{9}$$

where the pooled threshold $q_{\mathcal{R}_g}$ enters the maximum only if $\mathcal{R}_g \neq \varnothing$, i.e. only for families that contain at least one rare sub-type.

Because the score is one minus a probability, a larger threshold admits families with lower predicted probability; $\tau_g$ is thus the smallest threshold that is permissive enough for the hardest well-calibrated sub-type of $g$. The prediction set and the triage decision are then formed exactly as in (2). The calibration requires sub-type labels; inference does not. Fig. 1 depicts the complete procedure, and Algorithm 1 gives it in pseudo-code.

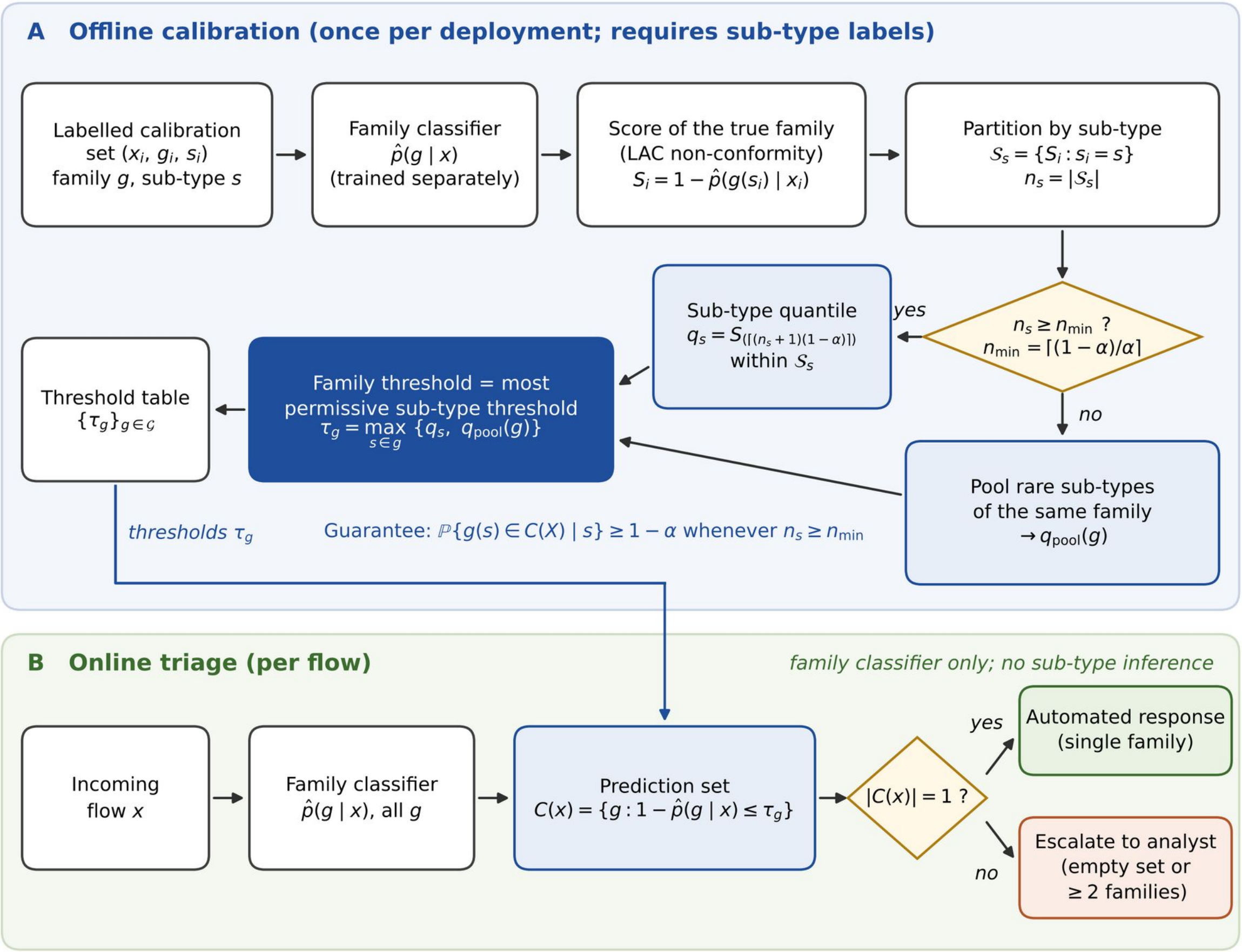

**Fig. 1.** Overview of SubMax-CP. (A) Offline calibration: the family classifier scores every labelled calibration sample against its true family; scores are partitioned by attack sub-type; each sub-type with at least $n_{\min} = \lceil (1 - \alpha)/\alpha \rceil$ samples receives its own split-conformal quantile $q_s$, rarer sub-types of the same family are pooled; and each family receives the maximum of its sub-type thresholds. (B) Online triage: the deployed IDS computes family probabilities only, forms the prediction set with the family thresholds, acts automatically on singleton sets and escalates empty or multi-family sets to an analyst. Sub-type labels are needed only in phase A.

**Algorithm 1.** SubMax-CP calibration and triage

**Input:** calibration set $\{(x_i, g_i, s_i)\}_{i=1}^{n}$; taxonomy $\pi$; trained family classifier $\hat{p}$; miscoverage level $\alpha$.

**Output:** family thresholds $\{\tau_g\}$; triage decision for a new flow $x$.

$n_{\min} \leftarrow \lceil (1 - \alpha)/\alpha \rceil$

**for** $i = 1, \ldots, n$ **do** $S_i \leftarrow 1 - \hat{p}(g_i \mid x_i)$

**for each** family $g \in \mathcal{G}$ **do**

  $\mathcal{T} \leftarrow \varnothing$; $\mathcal{R} \leftarrow \varnothing$

  **for each** sub-type $s$ with $\pi(s) = g$ **do**

    $\mathcal{S}_s \leftarrow \{ S_i : s_i = s \}$

    **if** $|\mathcal{S}_s| \geq n_{\min}$ **then** $\mathcal{T} \leftarrow \mathcal{T} \cup \{ S_{(\lceil (|\mathcal{S}_s|+1)(1-\alpha) \rceil)}(\mathcal{S}_s) \}$ **else** $\mathcal{R} \leftarrow \mathcal{R} \cup \mathcal{S}_s$

  **if** $\mathcal{R} \neq \varnothing$ **then**

    **if** $|\mathcal{R}| \geq n_{\min}$ **then** $\mathcal{T} \leftarrow \mathcal{T} \cup \{ S_{(\lceil (|\mathcal{R}|+1)(1-\alpha) \rceil)}(\mathcal{R}) \}$ **else** $\mathcal{T} \leftarrow \mathcal{T} \cup \{ q^{\text{fam}}_g \}$

  $\tau_g \leftarrow \max \mathcal{T}$

**Triage:** $C(x) \leftarrow \{ g : 1 - \hat{p}(g \mid x) \leq \tau_g \}$; **return** automate($C(x)$) if $|C(x)| = 1$, else escalate

### *4.2. Coverage guarantee*

**Theorem 1 (per-sub-type validity).** Fix a sub-type $s$ with $n_s \geq n_{\min}(\alpha)$. Suppose that the calibration samples of sub-type $s$ and a test sample $(X, G, \Sigma)$ with $\Sigma = s$ are exchangeable, and that the family classifier is fitted independently of them. Then the SubMax-CP prediction set satisfies

$$\mathbb{P}\{\, G \in C(X) \mid \Sigma = s \,\} \geq 1 - \alpha. \tag{10}$$

*Proof.* Conditional on $\Sigma = s$, the test score of the true family, $S(X, \pi(s))$, and the $n_s$ calibration scores in $\mathscr{S}_s$ are exchangeable, because the score function is fixed given the training data. By the standard split-conformal argument [6,7,25], the rank of the test score among the $n_s + 1$ scores is uniformly distributed (with ties broken uniformly), so $\mathbb{P}\{\, S(X, \pi(s)) \leq q_s \mid \Sigma = s \,\} \geq \lceil (n_s + 1)(1 - \alpha) \rceil / (n_s + 1) \geq 1 - \alpha$, where $q_s$ is defined in (7). By (9), $\tau_{\pi(s)} \geq q_s$. Hence the event $\{\, S(X, \pi(s)) \leq q_s \,\}$ implies $\{\, S(X, \pi(s)) \leq \tau_{\pi(s)} \,\}$, which by (2) is the event $\{\, \pi(s) \in C(X) \,\}$. Since $G = \pi(s)$, the claim follows.

**Corollary 1 (pooled sub-types).** If the pool $\mathscr{R}_g$ of rare sub-types of family $g$ has at least $n_{\min}$ samples and the pooled calibration and test samples are exchangeable, then $\mathbb{P}\{\, G \in C(X) \mid \Sigma \in \mathscr{R}_g \,\} \geq 1 - \alpha$. The proof is identical with $\mathscr{S}_s$ replaced by $\mathscr{S}_{\mathscr{R}g}$.

**Proposition 1 (minimum calibration size).** For a sub-type with $n_s < n_{\min}(\alpha)$ calibration samples, no split-conformal threshold computed from those samples alone guarantees (5) at level $1 - \alpha$ unless it admits the family for every input, i.e. $\tau = \infty$. *Proof sketch.* With $n_s$ exchangeable calibration scores, the largest guaranteed coverage of any finite order statistic is $n_s/(n_s + 1)$, which is below $1 - \alpha$ exactly when $n_s < (1 - \alpha)/\alpha$. Proposition 1 shows that the pooling step is not a heuristic but a necessity: without it, one rare sub-type forces its entire family to be included in every prediction set, and the escalation rate approaches 100% (Section 6.3).

### *4.3. Properties and design rationale*

*No sub-type inference at run time.* Since the sub-type of a test flow is unknown, the guarantee cannot rely on selecting the sub-type's own threshold. Taking the maximum over the sub-types of a family is the worst case over all sub-types compatible with that family; this is the natural conservative strategy for groups that are unobserved at test time (cf. the analysis of conditional coverage in [16]), specialised here to groups nested in the output classes. This specialisation is what makes the construction cheap: the maximum is taken only within one family, so the price of the guarantee is paid only where a family actually contains a hard sub-type.

*Model-agnostic and post-hoc.* SubMax-CP changes neither the classifier nor its training; it replaces $|\mathscr{G}|$ family thresholds by $|\mathscr{G}|$ different family thresholds. Calibration costs one sort per sub-type, $O(n \log n)$ in total, and inference costs one comparison per family, as for any Mondrian CP.

*Relation to family-level Mondrian CP.* The family-level threshold is a quantile of a mixture of sub-type score distributions and therefore cannot exceed the largest of the corresponding sub-type quantiles in the population; SubMax-CP thresholds are thus typically larger. Larger thresholds can only add families to a set: they convert empty sets into singletons and singletons into multi-family sets. Empirically, the first effect dominates on the hard sub-types, which is why SubMax-CP can reduce the total escalation rate (Section 6.4).

*Score choice.* Any non-conformity score can be used in (1). We use LAC as the primary score because it yields the smallest average sets [26] and report APS [27] as a robustness check.

# 5. Experimental setup

## *5.1. Datasets*

We use three public benchmarks (Table 2). CICIoMT2024 [2] provides separate training and test files with 18 sub-type labels in six families: Benign, DDoS, DoS, MQTT, Reconnaissance and Spoofing. CICIoT2023 [1] provides training, validation and test partitions with 34 sub-type labels in eight families (Benign, BruteForce, DDoS, DoS, Mirai, Reconnaissance, Spoofing and Web); the training and validation partitions are merged into the training side, and at most 1,500 rows per sub-type are sampled from each block of 500,000 rows to bound memory. Edge-IIoTset [3] (2,219,201 rows, 15 classes) is mapped to six families (Normal, DoS/DDoS, Information gathering, Man-in-the-middle, Injection and Malware) and divided into a stratified 70/30 train/test split, because it has no predefined split. After the leakage control of Section 5.2 (removal of identifier fields and of feature vectors shared by more than one family), the fingerprinting class no longer appears in the evaluation data, so that 14 of the 15 Edge-IIoTset classes are analysed.

**Table 2.** Datasets after leakage control and de-duplication. Unique rows are counted after removal of conflicting and duplicate feature vectors and of test vectors that also occur in the training data. Sub-types with fewer than $n_{min} = 19$ calibration samples refer to the test-side calibration design at $\alpha = 0.05$.

| Dataset | Train rows (unique) | Test rows (unique) | Features | Families | Sub-types | Sub-types < 19 cal. samples |
|---|---|---|---|---|---|---|
| CICIoMT2024 | 4,515,078 | 891,805 | 39 | 6 (5 groups) | 18 | 0 |
| CICIoT2023 | 466,366 | 94,610 | 40 | 8 (7 groups) | 34 | 3 |
| Edge-IIoTset | 308,604 | 132,260 | 35 | 6 | 14 | 3 |

## *5.2. Leakage control*

*Capture-clock artefact.* In CICIoMT2024 and CICIoT2023 the feature named IAT does not measure inter-arrival time for most rows. In our audit of all 72 official CICIoMT2024 capture files, its large values equal the Unix capture timestamp divided by 10 on alternate rows of non-flood traffic and divided by 20 on almost every row of flood traffic; decoding them places every file between 28 August and 14 September 2023, on weekdays and during office hours, with the official test file of each of the 21 attacks forming the chronologically last segment of the same recording. The released CIC extraction code contains a commented-out IAT definition together with an active reset of the first-packet timestamp to zero every 20 packets; under this logic one packet in 20 receives the absolute timestamp, and averaging over windows of 10 packets (non-flood) or 100 packets (flood) yields exactly the observed factors of 1/10 on alternate rows and 1/20 on every row. The first row of each flood file, whose window contains six timestamp packets, equals 6/100 of the timestamp, which is consistent with this mechanism. The artefact makes each attack occupy its own narrow IAT band: in our preliminary audit, removing IAT reduced LightGBM accuracy on the official CICIoMT2024 test split from 0.9961 to 0.7419 and on CICIoT2023 from 0.9717 to 0.8622, and IAT alone reached a macro-F1 of 0.751 on CICIoMT2024. This corroborates the capture-time interpretation reported independently in [20–23]. We therefore remove IAT from both CIC datasets.

*Other leakage sources.* We additionally remove Number and Weight, which act as processing constants in these releases [23], and the redundant Drate, Srate and LLC fields. For Edge-IIoTset we remove timestamps, IP addresses, ports, payloads, URIs, MQTT message contents, TCP acknowledgement raw values, UDP stream identifiers, transaction identifiers and checksums, and drop the binary attack indicator. In all datasets, feature vectors that occur with more than one family in the training data are removed, duplicates are collapsed, and test vectors that also occur in the training data are removed.

*Label grouping.* Without IAT, DDoS and DoS floods of the same protocol are largely indistinguishable in the CIC releases: in our audit, 33.9% of CICIoMT2024 DDoS test rows were predicted as DoS, in line with the 35% reported by Eltaief [20]. For the two CIC datasets the primary analysis therefore merges the DDoS and DoS families into one *Flood* group (five groups for CICIoMT2024, seven for CICIoT2023), while every sub-type keeps its own label. Results on the unmerged families lead to the same conclusions with respect to coverage (Appendix A, Tables A.1 and A.2).

### *5.3. Classifiers*

To show that the findings do not depend on one model family, we use three classifiers with different inductive biases: LightGBM [32] (multiclass objective, learning rate 0.1, 63 leaves, up to 1,000 trees with early stopping on a 10% validation split, row and column subsampling of 0.8, balanced class weights), ExtraTrees [33] (200 trees, minimum leaf size 2, $\sqrt{d}$ features per split, balanced class weights) and a multilayer perceptron [34] (hidden layers of 128 and 64 units, batch size 512, learning rate $10^{-3}$, early stopping, at most 60 epochs) on signed-log-transformed and standardised features. Training data are capped at 200,000 rows per family for LightGBM and 60,000 for the other two models. A family classifier serves all family-model methods, and a sub-type classifier with the same architecture (capped at 60,000 and 20,000 rows per sub-type, respectively) serves the sub-type-model baselines.

### *5.4. Calibration designs*

Each training side is split 70/30, stratified by sub-type, into a fitting part and a training-side calibration part (capped at 30,000 samples per sub-type). We evaluate two calibration designs. In the *test-side* design, which satisfies the exchangeability assumption, a stratified random 20% of the test split serves as calibration data and the remaining 80% as evaluation data; it reflects a deployment that labels a small sample of its own traffic. In the *training-side* design, the training-side calibration part is used, and the full evaluation part is the same as in the test-side design; it exposes the methods to any distribution shift between the training and test captures. Unless stated otherwise, results refer to the test-side design.

### *5.5. Baselines*

We compare seven methods that all output family-level (or group-level) prediction sets: (i) *Marginal CP*, one LAC threshold for all families; (ii) *Family-Mondrian CP* [6], one threshold per family, the standard class-conditional remedy; (iii) *Clustered CP (family model)* [12], in which sub-types are embedded by the quantiles $\{0.5, 0.6, 0.7, 0.8, 0.9, 1 - \alpha\}$ of their family scores computed on 30% of their calibration samples, clustered by $k$-means with $k = \text{round}(\sqrt{m})$ for $m$ eligible sub-types, sharing one threshold per cluster, with ineligible sub-types assigned the marginal threshold, and the family threshold taken as the maximum over its sub-types; (iv) *Clustered CP (sub-type model)*, the original flat setting of [12] applied to the sub-type classifier, with label sets mapped to families; (v) *Sub-type-model Mondrian CP*, Mondrian CP on the sub-type classifier with label sets mapped to families (bottom-up hierarchical CP); (vi) *SubMax-CP without pooling*; and (vii) *SubMax-CP*.

### *5.6. Metrics and protocol*

For each method we report marginal coverage; the *worst sub-type coverage*, i.e. the minimum coverage of the family set over all sub-types with at least $n_{\min}$ calibration samples, which is the quantity guaranteed by Theorem 1; the number of sub-types with coverage below 0.90; the escalation rate, decomposed into empty and multi-family sets; and the share of misclassified flows that are escalated. We evaluate $\alpha \in \{0.01, 0.025, 0.05, 0.10\}$, the LAC and APS scores, three classifiers and three random seeds (which govern the training subsample, the fitting/calibration split and the test-side calibration sample), giving 72 settings per dataset and 216 in total for each method and design. A setting *meets the target* if its worst sub-type coverage is at least $1 - \alpha - 0.01$, a tolerance of one percentage point for finite-sample fluctuation. All experiments were run on CPU in Python with LightGBM and scikit-learn. Parts of the analysis code were developed with the assistance of an AI coding assistant (Claude, Anthropic); all code was reviewed by the authors, and all reported results were verified against the experimental outputs.

# 6. Results

## *6.1. Classification performance after leakage control*

**Table 3.** Family and sub-type classification performance on the test split after leakage control (mean ± standard deviation over three seeds). These are the point predictions on which all conformal methods operate. Family metrics refer to the unmerged families (six for CICIoMT2024, eight for CICIoT2023 and six for Edge-IIoTset); the DDoS/DoS merging of Section 5.2 applies only to the conformal analysis.

| Dataset | Classifier | Family accuracy | Family macro-F1 | Sub-type accuracy | Sub-type macro-F1 |
| --- | --- | --- | --- | --- | --- |
| CICIoMT2024 | LightGBM | 0.737 ± 0.009 | 0.787 ± 0.015 | 0.708 ± 0.002 | 0.693 ± 0.004 |
| | ExtraTrees | 0.803 ± 0.001 | 0.775 ± 0.001 | 0.765 ± 0.002 | 0.669 ± 0.002 |
| | MLP | 0.725 ± 0.014 | 0.805 ± 0.007 | 0.691 ± 0.013 | 0.658 ± 0.004 |
| CICIoT2023 | LightGBM | 0.861 ± 0.001 | 0.734 ± 0.001 | 0.835 ± 0.001 | 0.670 ± 0.002 |
| | ExtraTrees | 0.817 ± 0.002 | 0.687 ± 0.003 | 0.829 ± 0.000 | 0.665 ± 0.002 |
| | MLP | 0.852 ± 0.006 | 0.678 ± 0.006 | 0.832 ± 0.001 | 0.659 ± 0.003 |
| Edge-IIoTset | LightGBM | 0.998 ± 0.000 | 0.971 ± 0.001 | 0.984 ± 0.000 | 0.878 ± 0.024 |
| | ExtraTrees | 0.994 ± 0.001 | 0.928 ± 0.006 | 0.983 ± 0.000 | 0.866 ± 0.007 |
| | MLP | 0.994 ± 0.000 | 0.880 ± 0.021 | 0.982 ± 0.000 | 0.754 ± 0.013 |

Table 3 shows that, once the capture-clock artefact and the other leakage sources are removed, the CIC benchmarks are far from solved. Family macro-F1 on CICIoMT2024 is 0.775–0.805 and sub-type macro-F1 0.658–0.693; on CICIoT2023 family macro-F1 is 0.678–0.734. These values agree with independent leakage-controlled evaluations: Eltaief [20] reports a six-category macro-F1 of 0.794 for LightGBM on CICIoMT2024 without IAT, against 0.787 for our LightGBM, and Noura and Salman [23] report 0.770 on the published CICIoMT2024 features. Edge-IIoTset remains easier (family accuracy $\geq 0.994$), but its sub-type macro-F1 of 0.754–0.878 reveals hard minority sub-types. Uncertainty quantification is therefore not a refinement but a necessity on all three benchmarks.

## *6.2. Family-level guarantees conceal sub-type failures*

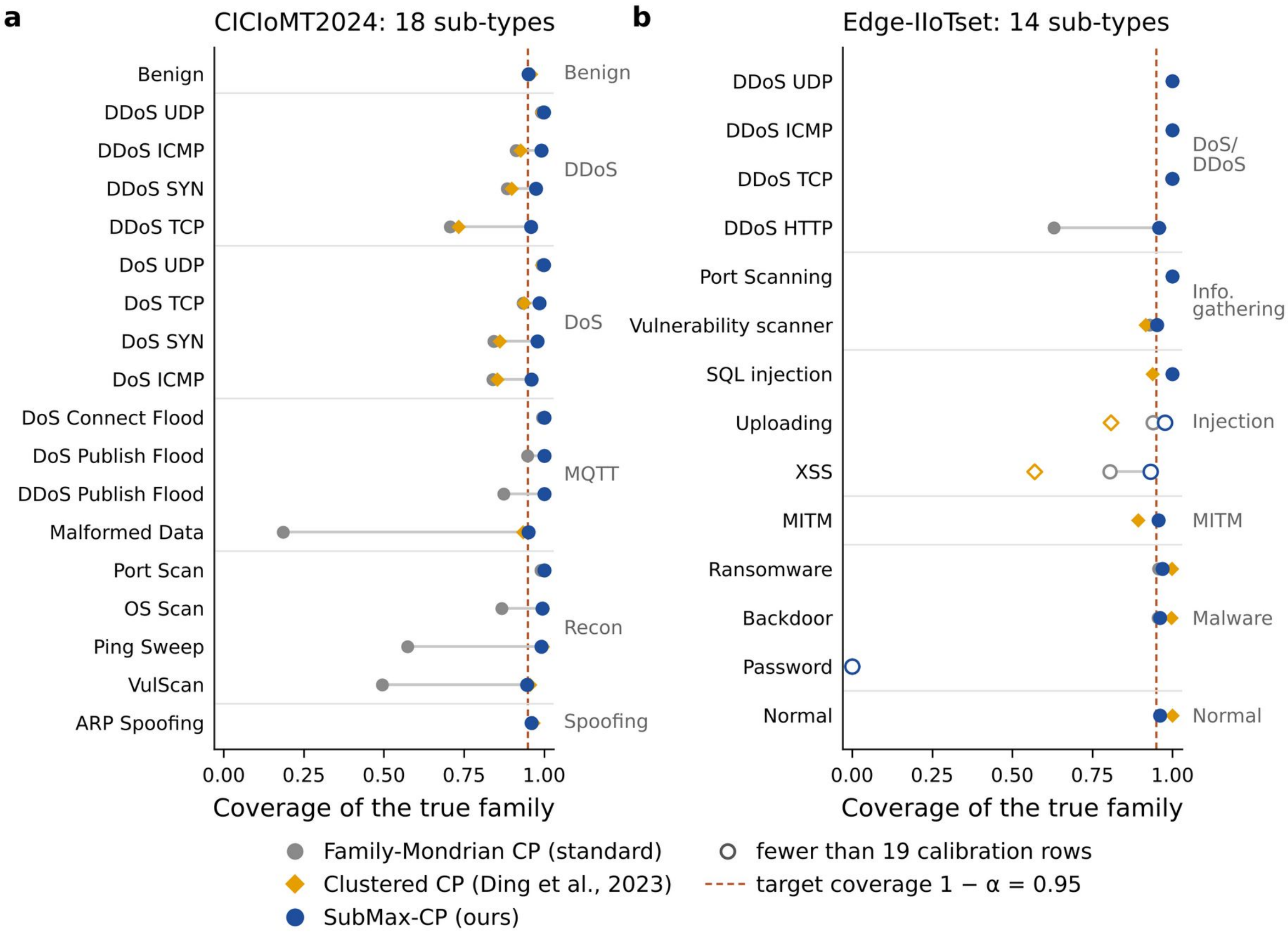

**Fig. 2.** Coverage of the true family for every attack sub-type at $\alpha = 0.05$ (LAC score, test-side calibration; mean over three classifiers × three seeds). (a) CICIoMT2024 with DDoS and DoS merged into one flood group; sub-types are listed under their original family. (b) Edge-IIoTset. Family-Mondrian CP (grey) meets its family-level guarantee but leaves malformed MQTT data, vulnerability scans, ping sweeps and HTTP DDoS far below the 0.95 target; Clustered CP (orange) repairs some sub-types but not all; SubMax-CP (blue) brings every sufficiently calibrated sub-type to the target. Open markers denote sub-types with fewer than 19 calibration samples, which SubMax-CP pools within their family; Edge-IIoTset password attacks (3 calibration samples) are not covered by any method. The corresponding values for the 34 CICIoT2023 sub-types are given in Appendix C (Table C.1).

Fig. 2 makes the central problem visible. On CICIoMT2024, family-level Mondrian CP achieves its nominal marginal coverage of 0.950, yet 8.4 of 18 sub-types on average are covered below 0.90. Malformed MQTT data are covered in only 0.185 of cases, vulnerability scans in 0.494, ping sweeps in 0.574 and TCP DDoS in 0.706. These sub-types are not exotic: ping sweeps are the canonical first step of network reconnaissance, and malformed MQTT packets target the protocol on which medical IoT telemetry relies. The mechanism of Section 3.3 is directly visible in the reconnaissance family, where 3841 port-scan and 34 ping-sweep calibration samples share one threshold. On Edge-IIoTset, HTTP DDoS is covered in 0.630 of cases. SubMax-CP raises these sub-types to 0.950, 0.947, 0.991, 0.959 and 0.957, respectively, while leaving well-covered sub-types essentially unchanged (e.g. benign traffic 0.952 → 0.952). Even the Edge-IIoTset injection sub-types, which fall below $n_{\min}$ and are pooled, reach 0.975 (uploading) and 0.931 (XSS) through the pooled threshold. The only uncovered sub-type, Edge-IIoTset password attacks with three calibration samples, lies below the minimum sample size of Proposition 1 for every method.

## *6.3. Main comparison*

**Table 4.** Main results at $\alpha = 0.05$ (LAC score, test-side calibration). Values are means over three classifiers × three seeds; brackets give the range of classifier means. Worst sub-type coverage is taken over sub-types with at least $n_{min} = 19$ calibration samples; the number of sub-types below 0.90 includes all sub-types. Escalation = empty + multi-family sets (in %).

| Method | Marginal coverage | Worst sub-type coverage | Sub-types < 0.90 | Escalation (%) | Empty (%) | Multi-family (%) |
| --- | --- | --- | --- | --- | --- | --- |
| **CICIoMT2024** | | | | | | |
| Marginal CP | 0.950 | 0.001 [0.00–0.00] | 8.7 | 5.0 [5.0–5.0] | 5.0 | 0.0 |
| Family-Mondrian CP | 0.950 | 0.185 [0.15–0.22] | 8.4 | 5.3 [5.3–5.3] | 4.3 | 1.0 |
| Clustered CP (family model) | 0.960 | 0.716 [0.52–0.82] | 3.6 | 5.4 [5.1–5.7] | 3.2 | 2.2 |
| Clustered CP (sub-type model) | 0.992 | 0.774 [0.69–0.82] | 2.0 | 39.6 [18.1–67.1] | 0.1 | 39.5 |
| Sub-type-model Mondrian CP | 0.996 | 0.951 [0.95–0.95] | 0.0 | 73.0 [27.9–98.1] | 0.0 | 73.0 |
| SubMax-CP without pooling | 0.990 | 0.937 [0.93–0.94] | 0.0 | 2.4 [1.9–2.8] | 0.2 | 2.2 |
| **SubMax-CP (ours)** | **0.990** | **0.937 [0.93–0.94]** | **0.0** | **2.4 [1.9–2.8]** | **0.2** | **2.2** |
| **CICIoT2023** | | | | | | |
| Marginal CP | 0.951 | 0.183 [0.04–0.28] | 13.8 | 3.0 [1.5–4.8] | 0.5 | 2.5 |
| Family-Mondrian CP | 0.953 | 0.124 [0.01–0.21] | 4.2 | 16.8 [15.5–17.6] | 2.8 | 14.0 |
| Clustered CP (family model) | 0.987 | 0.892 [0.85–0.93] | 0.6 | 15.4 [14.3–16.4] | 0.2 | 15.1 |
| Clustered CP (sub-type model) | 0.971 | 0.503 [0.25–0.80] | 8.2 | 16.1 [15.4–17.1] | 1.7 | 14.4 |
| Sub-type-model Mondrian CP | 0.978 | 0.944 [0.94–0.95] | 0.0 | 100.0 [100.0–100.0] | 0.0 | 100.0 |
| SubMax-CP without pooling | 0.991 | 0.948 [0.95–0.95] | 0.0 | 100.0 [100.0–100.0] | 0.0 | 100.0 |
| **SubMax-CP (ours)** | **0.988** | **0.946 [0.94–0.95]** | **0.0** | **17.7 [16.5–18.3]** | **0.2** | **17.5** |
| **Edge-IIoTset** | | | | | | |
| Marginal CP | 0.952 | 0.018 [0.00–0.05] | 6.8 | 4.8 [4.7–5.0] | 4.8 | 0.0 |
| Family-Mondrian CP | 0.958 | 0.630 [0.61–0.66] | 3.0 | 4.0 [2.7–4.8] | 3.8 | 0.2 |
| Clustered CP (family model) | 0.994 | 0.812 [0.70–0.88] | 3.9 | 0.7 [0.5–0.9] | 0.5 | 0.3 |
| Clustered CP (sub-type model) | 0.960 | 0.309 [0.00–0.58] | 5.4 | 4.0 [2.7–4.7] | 3.9 | 0.1 |
| Sub-type-model Mondrian CP | 0.961 | 0.939 [0.93–0.95] | 0.0 | 100.0 [100.0–100.0] | 0.0 | 100.0 |
| SubMax-CP without pooling | 0.973 | 0.940 [0.94–0.94] | 0.0 | 100.0 [100.0–100.0] | 0.0 | 100.0 |
| **SubMax-CP (ours)** | **0.970** | **0.940 [0.94–0.94]** | **1.3** | **3.7 [1.6–5.9]** | **2.7** | **1.0** |

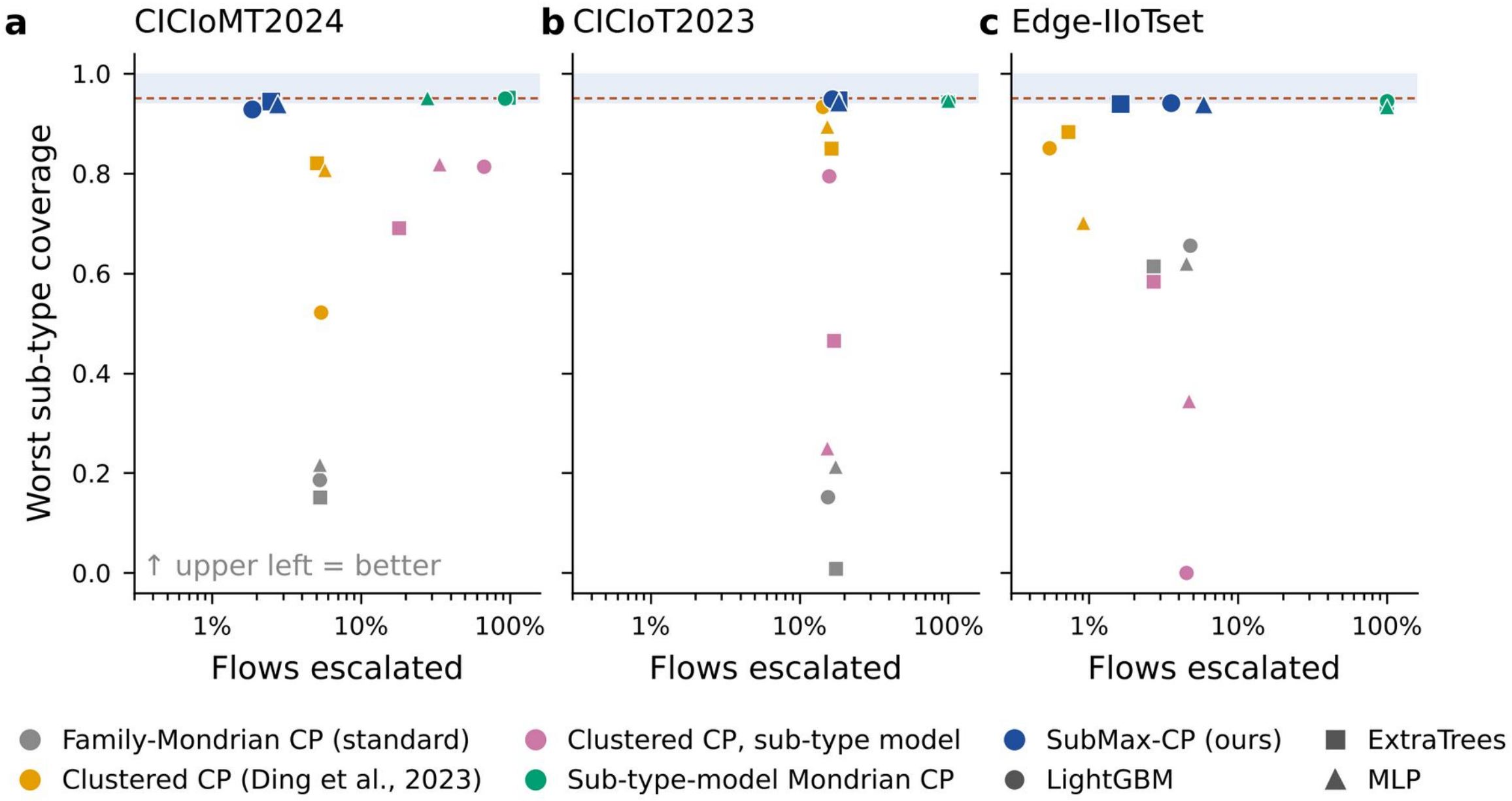

**Fig. 3.** Coverage–workload trade-off at $\alpha = 0.05$ (LAC, test-side calibration). Each marker is one classifier (mean over three seeds); the horizontal axis is the share of flows escalated (log scale) and the vertical axis the worst coverage over sufficiently calibrated sub-types. The shaded band marks the target region (within 0.01 of 0.95). SubMax-CP (blue) is the only method that lies in the target band at low escalation on all three datasets and for all three classifiers.

Table 4 and Fig. 3 compare all methods. SubMax-CP is the only method that reaches the per-sub-type target on every dataset and with every classifier at a practical escalation rate. Its worst sub-type coverage is 0.937 on CICIoMT2024, 0.946 on CICIoT2023 and 0.940 on Edge-IIoTset, with classifier means between 0.928 and 0.949, and no sufficiently calibrated sub-type falls below 0.90. Family-Mondrian CP leaves the worst sub-type at 0.185, 0.124 and 0.630, i.e. SubMax-CP improves the guaranteed quantity by 5.1×, 7.6× and 1.5×. It does so while *reducing* escalation on CICIoMT2024 (2.4% versus 5.3%) and Edge-IIoTset (3.7% versus 4.0%) and adding 0.9 percentage points on CICIoT2023.

Clustered CP on the family model, the strongest established method for class-conditional coverage with many classes, improves on family-level Mondrian CP but does not reach the target on any dataset: its worst sub-type coverage is 0.716, 0.892 and 0.812, and it is unstable across classifiers (0.52–0.82 on CICIoMT2024). Clustering by score quantiles groups sub-types whose quantile profiles are similar on the clustering split, but a shared threshold remains too strict for the hardest member of a cluster; on Edge-IIoTset, the sub-type-model variant assigns SQL injection to a cluster whose shared threshold lies far below its own quantile, and its coverage collapses to zero for one classifier. The bottom-up sub-type-model Mondrian CP attains per-sub-type coverage (0.951, 0.944, 0.939) but escalates 73.0%, 100.0% and 100.0% of flows: calibrating each of 14–34 sub-type labels separately inflates the label sets so much that almost no mapped family set is a singleton. SubMax-CP achieves the same guarantee at 31×, 5.7× and 27× lower escalation. Finally, SubMax-CP without pooling escalates 100% of flows on CICIoT2023 and Edge-IIoTset, where three sub-types each have fewer than 19 calibration samples, which confirms empirically that the pooling step of Section 4.1 is indispensable.

### *6.4. Anatomy of escalation*

The decomposition of escalations in Table 4 and Fig. 5b exposes a failure mode of family-level Mondrian CP that coverage figures alone do not show. On CICIoMT2024, 4.3% of all flows receive an *empty* prediction set under family-level calibration, against 0.2% under SubMax-CP; on CICIoT2023 the figures are 2.8% and 0.2%. These empty sets are concentrated on the hard sub-types: the classifier assigns their true family a probability below the strict family threshold and assigns no other family enough probability either. SubMax-CP converts most of them into correct singleton decisions and pays for this with a modest increase in multi-family sets (CICIoMT2024: 1.0% → 2.2%; CICIoT2023: 14.0% → 17.5%; Edge-IIoTset: 0.2% → 1.0%). For an analyst, an ambiguous set is the more useful escalation, because it names the candidate families. The share of misclassified flows that are escalated rises from 48.8% to 87.0% on CICIoMT2024 and from 94.6% to 98.1% on CICIoT2023.

### *6.5. Robustness across miscoverage levels, classifiers and scores*

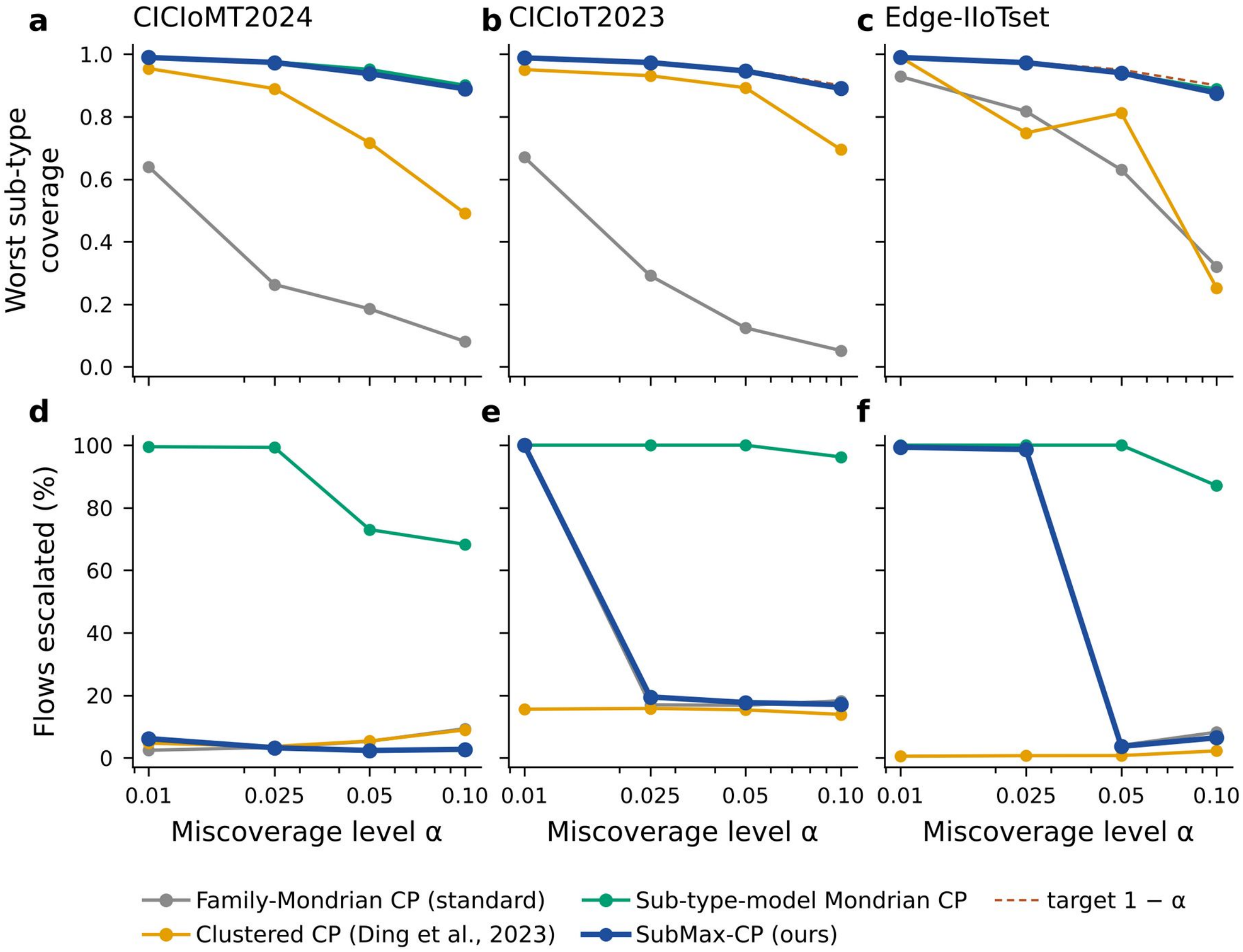

**Fig. 4.** Effect of the miscoverage level $\alpha$ (LAC, test-side calibration; mean over three classifiers × three seeds). (a–c) Worst coverage over sufficiently calibrated sub-types; the dashed line is the target $1 - \alpha$. (d–f) Share of flows escalated. SubMax-CP tracks the target at every $\alpha$; Family-Mondrian CP falls further below it as $\alpha$ grows; Clustered CP degrades sharply for $\alpha \geq 0.025$; the sub-type-model Mondrian CP meets the target only by escalating most of the traffic.

Fig. 4 varies $\alpha$ from 0.01 to 0.10. SubMax-CP follows the target line closely on all three datasets: its worst sub-type coverage is 0.989, 0.973, 0.937 and 0.889 on CICIoMT2024 for $\alpha = 0.01$, 0.025, 0.05 and 0.10, against targets of 0.99, 0.975, 0.95 and 0.90. Family-Mondrian CP diverges further from the target as $\alpha$ increases (CICIoMT2024: 0.640 at $\alpha = 0.01$ but 0.081 at $\alpha = 0.10$), because a looser family threshold sacrifices the hard sub-types first. Clustered CP meets the target only at $\alpha = 0.01$ on Edge-IIoTset and degrades to 0.491, 0.695 and 0.253 at $\alpha = 0.10$.

The escalation panels reveal an intrinsic cost of strict guarantees. At $\alpha = 0.01$ on CICIoT2023 and at $\alpha \leq 0.025$ on Edge-IIoTset, SubMax-CP escalates 99.9% and 98.6% of flows, and so does family-level Mondrian CP (99.9% and 98.3%), which nonetheless fails the target. At these levels some sub-types are classified with too little confidence for any family threshold to cover 99% (or 97.5%) of them without also admitting other families for most flows. SubMax-CP makes this cost explicit and attributable to specific sub-types; it does not create it. For $\alpha \in \{0.05, 0.10\}$, SubMax-CP escalates 2.4–2.7% of flows on CICIoMT2024, 17.1–17.7% on CICIoT2023 and 3.7–6.4% on Edge-IIoTset.

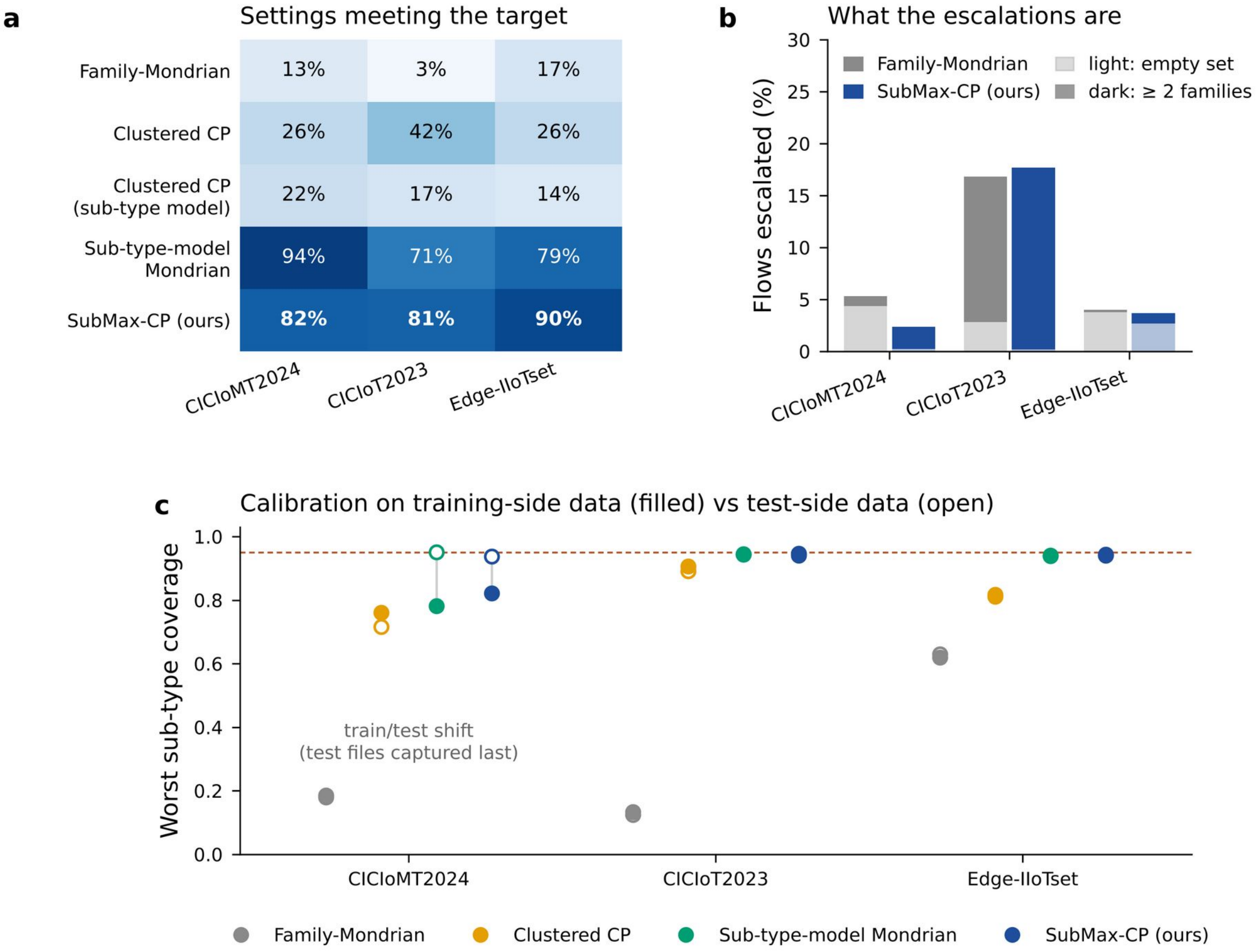

**Fig. 5.** Robustness and limits of the guarantee. (a) Share of the 72 settings per dataset (3 classifiers × 2 scores × 4 $\alpha$ levels × 3 seeds) in which the worst coverage over sufficiently calibrated sub-types reaches $1 - \alpha - 0.01$ (test-side calibration). (b) Escalated flows at $\alpha = 0.05$ (LAC) split into empty sets (light) and multi-family sets (dark) for Family-Mondrian CP and SubMax-CP. (c) Worst sub-type coverage at $\alpha = 0.05$ (LAC) when calibrating on training-side data (filled) versus test-side data (open); the gap on CICIoMT2024 reflects the train/test shift of its official split.

Fig. 5a aggregates all 216 settings. SubMax-CP meets the per-sub-type target in 82%, 81% and 90% of settings on CICIoMT2024, CICIoT2023 and Edge-IIoTset, compared with 13%, 3% and 17% for family-level Mondrian CP, 26%, 42% and 26% for Clustered CP and 22%, 17% and 14% for Clustered CP on the sub-type model. With the LAC score alone, family-level Mondrian CP never meets the target on any dataset, while SubMax-CP meets it in 69%, 92% and 89% of settings. The sub-type-model Mondrian CP reaches comparable rates (94%, 71%, 79%) but at the escalation cost documented above. A per-sub-type significance analysis (Appendix B, Table B.1) that accounts for evaluation-set size finds no sufficiently calibrated sub-type significantly below target for SubMax-CP in any LAC setting on CICIoT2023 and Edge-IIoTset and only two marginal shortfalls on CICIoMT2024 (0.889 against 0.90 and 0.928 against 0.95), whereas family-level Mondrian CP and both clustered variants have significant shortfalls in 75–100% of settings. These small residual gaps are expected and do not contradict Theorem 1. The theorem bounds the coverage of each fixed sub-type in expectation over the calibration sample, whereas the worst sub-type coverage is the minimum of 14 to 34 empirical estimates obtained from one finite calibration and evaluation split. Each estimate fluctuates around its expectation, with a calibration-induced spread that grows as $n_s$ decreases (e.g. $n_s = 34$ for ping sweeps in CICIoMT2024), and the minimum of several such estimates is biased downwards: if $\hat{C}_s$ denotes the empirical coverage of sub-type $s$, then $\mathbb{E}[\min_s \hat{C}_s] \leq \min_s \mathbb{E}[\hat{C}_s]$. An empirical worst case one to two percentage points below $1 - \alpha$ is therefore consistent with every sub-type being individually valid; the significance analysis above is conservative in this respect, because its standard errors account only for the evaluation sample and not for the variability of the calibration sample.

With the APS score, SubMax-CP retains its coverage (worst sub-type 0.949, 0.942 and 0.939 at $\alpha = 0.05$), whereas family-level Mondrian CP reaches only 0.711, 0.600 and 0.719. However, APS inflates escalation for all methods (SubMax-CP: 91.3%, 74.2% and 28.4%), because the classifiers assign near-certain probabilities to most flows and APS accumulates the full probability mass of the predicted family. LAC is therefore the appropriate score for conformal IDS triage, and SubMax-CP's advantage holds under both.

### *6.6. Calibration under distribution shift*

Fig. 5c contrasts the two calibration designs. On CICIoT2023 and Edge-IIoTset, whose training and test sides are statistically exchangeable, calibrating on training-side data is as effective as test-side calibration: SubMax-CP reaches 0.941 and 0.944 at 15.0% and 4.2% escalation, while family-level Mondrian CP remains at 0.134 and 0.620. On CICIoMT2024, whose official test files are the chronologically last segments of each recording (Section 5.2), every method loses coverage under training-side calibration, as the exchangeability assumption of Theorem 1 no longer holds. Even then, SubMax-CP retains a worst sub-type coverage of 0.822, against 0.180 for family-level Mondrian CP, 0.761 for Clustered CP and 0.781 for the sub-type-model Mondrian CP.

A time-ordered analysis on CICIoMT2024 (Appendix D, Tables D.1 and D.2), in which every test row was assigned its capture time decoded from IAT, confirms that the residual gap is caused by shift rather than by the method. Calibrating on the earliest 20% of each sub-type's test traffic gave a worst-family coverage of 0.859, determined by benign traffic, and the benign error rate of the LightGBM classifier rose from at most 1.6% between 09:00 and 12:59 to 33.4% between 13:00 and 13:19 local time, at the end of the capture session. Weighted conformal prediction for covariate shift [35], using unlabelled test data only, raised the worst-family coverage under training-side calibration only to 0.881. Even in the time-ordered design, sub-type-level calibration reduced the number of sub-types below 0.90 from about 9.7 to about 1.3 at 1.7% escalation. Conformal triage therefore requires a calibration sample that is representative of the deployment traffic; given such a sample, SubMax-CP delivers per-sub-type validity, and without it, it still degrades far more gracefully than family-level calibration.

## 7. Comparison with published results

No published study reports sub-type-level conformal coverage on these benchmarks, so a like-for-like comparison of the guarantee is not possible. Table 5 therefore compares our results with the closest quantities reported in the literature, using the exact values given in each source, and marks where conditions differ.

**Table 5.** Comparison with values reported in the literature. Our values are means over three classifiers × three seeds unless stated otherwise. Recall of point predictions and coverage of prediction sets are different quantities: a prediction set that covers the true family either identifies it as a singleton or escalates the flow to an analyst; it never silently assigns another family.

| Study (dataset) | Setting reported | Reported value | This work (comparable quantity) |
|---|---|---|---|
| Eltaief [20] (CICIoMT2024) | Six-category macro-F1, LightGBM, IAT removed | 0.794 | 0.787 (LightGBM macro-F1 over the six unmerged families, IAT removed) |
| Eltaief [20] (CICIoMT2024) | DDoS windows predicted as DoS, IAT removed | 35% | 33.9% (LightGBM, preliminary audit) |
| Noura and Salman [23] (CICIoMT2024) | Category macro-F1 on published features | 0.770 | 0.775–0.805 (three classifiers) |
| Qasim and Lu [21] (CICIoMT2024) | LightGBM recall on rows without the IAT timestamp: ARP spoofing | 0.537 | 0.960 coverage by SubMax-CP ($\alpha = 0.05$) |
| Qasim and Lu [21] (CICIoMT2024) | … malformed MQTT data | 0.565 | 0.950 coverage by SubMax-CP |
| Qasim and Lu [21] (CICIoMT2024) | … vulnerability scans | 0.393 | 0.947 coverage by SubMax-CP |
| Qasim and Lu [21] (CICIoMT2024) | … OS scans | 0.837 | 0.994 coverage by SubMax-CP |
| Li [10] (RT-IoT2022; different dataset) | Traffic-aware CP, $\alpha = 0.05$: coverage / escalation | 0.967 / 96.4% | worst sub-type ≥ 0.93 / 1.6–18.3% (three IoT datasets) |
| Li [10] (CIC-IDS-2018; different dataset) | Traffic-aware CP, $\alpha = 0.05$: coverage / escalation | 0.950 / 100% | as above |
| Althani [11] (Microsoft KPI; time series) | Class-conditional CP abstention rate, $\alpha = 0.01$ | 65.9% | 6.2% escalation on CICIoMT2024 at $\alpha = 0.01$ |

Three observations follow. First, our leakage-controlled classifiers reproduce the performance level reported by independent audits of CICIoMT2024 (0.787 versus 0.794 macro-F1), so the gains of SubMax-CP are not obtained on an unusually strong or weak base model. Second, the sub-types that Qasim and Lu [21] identify as weakly detected once the capture-time signal is unavailable (ARP spoofing, malformed MQTT data and vulnerability scans, with recalls of 0.39–0.57) are exactly the sub-types whose failure family-level conformal calibration conceals in our experiments; SubMax-CP covers them in 0.947–0.960 of cases, so that a missed detection is replaced by an escalation instead of a silent misclassification. Third, prior conformal detectors that attain class-level coverage on other benchmarks do so at escalation rates of 96–100% [10] or abstention rates of up to 66% [11]; SubMax-CP attains the stronger, sub-type-level guarantee at $\alpha = 0.05$ with 1.6–18.3% escalation. These comparisons span different datasets and are indicative, but they show that per-attack guarantees and an operationally viable workload are not mutually exclusive.

# 8. Discussion

## *8.1. Implications for IDS evaluation and deployment*

The results establish that a conformal guarantee is only as meaningful as the partition on which it is conditioned. Reporting marginal or family-level coverage for an IDS, as is current practice, can certify a system that misses specific attacks most of the time. We recommend that conformal IDS evaluations report the worst coverage over attack sub-types alongside the escalation rate, decomposed into empty and ambiguous sets, and that deployments calibrate at the sub-type level. SubMax-CP makes this recommendation cheap to follow: it requires sub-type labels only for a calibration sample, which security teams routinely produce when they triage incidents, and leaves the deployed family classifier, its interface and its inference cost unchanged. Because the family thresholds are computed from named sub-types, the method also explains its own cost: each family threshold is attributable to the sub-type that set it, which tells an operator which attack drives the analyst workload and where additional labelled data or features would help most.

## *8.2. Scope and future directions*

Like every conformal method, SubMax-CP inherits a small number of well-understood conditions, which also point to natural extensions of this work.

*Representative calibration data.* The guarantee of Theorem 1 rests on exchangeability between the calibration and test samples of each sub-type. This condition is met when the calibration sample is drawn from the deployment traffic, as in our test-side design. Where training and deployment captures differ, as in the chronologically ordered CICIoMT2024 split (Section 6.6), all conformal methods lose part of their nominal coverage; SubMax-CP retains by far the highest sub-type coverage in this regime, and periodic recalibration on recent labelled traffic, or its combination with shift-aware weighting, offers a direct path to restoring the full guarantee.

*Very rare sub-types.* For sub-types with fewer than $\lceil (1 - \alpha)/\alpha \rceil$ calibration samples, an individual finite-sample guarantee is mathematically unattainable for any split-conformal method (Proposition 1). SubMax-CP covers such sub-types jointly through within-family pooling, which in our experiments still brought the pooled Edge-IIoTset injection sub-types close to the target. Collecting a modest number of additional labelled samples, on the order of 20 per sub-type at $\alpha = 0.05$, is sufficient to extend the individual guarantee to them.

*Choice of operating point.* At very strict miscoverage levels ($\alpha = 0.01$) on two of the three datasets, a per-sub-type guarantee is attainable only with a high escalation rate, for every calibration rule we evaluated. This reflects the limited confidence of current classifiers on the hardest sub-types rather than a property of SubMax-CP, which makes the cost transparent by attributing each family threshold to the sub-type that sets it. Operating points of $\alpha \in [0.05, 0.10]$ provide a favourable balance, and the attributed thresholds identify where better features would yield the largest gains.

*Quality of sub-type labels.* Because each family threshold is the maximum over its sub-type thresholds, a sub-type whose calibration labels are noisy can raise the threshold, and hence the escalation rate, of its whole family. SubMax-CP makes such effects directly visible: the threshold table records which sub-type sets each family threshold, so that an unexpectedly permissive threshold can be traced to its source and its labels reviewed before deployment.

*Previously unseen attack types.* SubMax-CP is designed to certify coverage for the attack sub-types represented in the calibration data. Detection of entirely new attack classes is a complementary, open-set problem; in a preliminary experiment in which the reconnaissance family was withheld from training, 43% of the withheld flows were escalated, whereas most of the remaining flows (73%) were assigned to the benign class (Appendix E, Table E.1). Combining sub-type-level conformal triage with novelty detection is therefore a promising direction.

*Validation on operational traffic.* The three benchmarks were recorded in controlled testbeds. We removed all known leakage sources to make the evaluation as realistic as possible, and a validation on operational network traffic is a natural next step to confirm the absolute coverage and workload figures reported here.

# 9. Conclusion

Conformal prediction promises IDS operators a guarantee on how often the true attack class is retained, and class-conditional calibration has been the accepted way to extend that guarantee to rare classes. We have shown that, for the hierarchical label spaces of modern IoT benchmarks, this guarantee holds only on average over attack sub-types and conceals sub-types that are covered as rarely as 1% of the time. SubMax-CP closes this gap with a post-hoc calibration rule that computes one conformal threshold per sub-type, gives each family the most permissive threshold of its sub-types and pools sub-types that are too rare to be calibrated individually. It provably guarantees coverage for every sufficiently calibrated sub-type while the IDS continues to predict only families. Across three benchmarks, three classifier families, two scores and four miscoverage levels, SubMax-CP met the per-sub-type target in 81–90% of settings, against at most 42% for established alternatives that operate at comparable workload, and it did so with 1.6–18% escalation, whereas the only alternative with comparable coverage escalated 28–100% of flows. Future work will extend the guarantee to drifting traffic through online recalibration and combine sub-type-level triage with open-set detection.

# CRediT authorship contribution statement

**Alireza Mohammadi:** Conceptualization, Methodology, Software, Validation, Formal analysis, Investigation, Data curation, Visualization, Writing – original draft. **Ali Yavari:** Validation, Verification, Supervision.

# Declaration of competing interest

The authors declare that they have no known competing financial interests or personal relationships that could have appeared to influence the work reported in this paper.

# Data availability

All datasets used in this study are publicly available from their original providers (CICIoT2023, CICIoMT2024 and Edge-IIoTset). The code for preprocessing, leakage control, all conformal methods and all experiments is available at https://github.com/alirezamohamadiam/SubMax-CP.

# Funding

This research did not receive any specific grant from funding agencies in the public, commercial, or not-for-profit sectors.

# Declaration of generative AI and AI-assisted technologies in the manuscript preparation process

During the preparation of this work the authors used Claude (Anthropic) to improve the language and readability of the manuscript. After using this tool, the authors reviewed and edited the content as needed and take full responsibility for the content of the published article.

# References

[1] E.C.P. Neto, S. Dadkhah, R. Ferreira, A. Zohourian, R. Lu, A.A. Ghorbani, CICIoT2023: A real-time dataset and benchmark for large-scale attacks in IoT environment, Sensors 23 (13) (2023) 5941.

[2] S. Dadkhah, E.C.P. Neto, R. Ferreira, R.C. Molokwu, S. Sadeghi, A.A. Ghorbani, CICIoMT2024: A benchmark dataset for multi-protocol security assessment in IoMT, Internet of Things 28 (2024) 101351.

[3] M.A. Ferrag, O. Friha, D. Hamouda, L. Maglaras, H. Janicke, Edge-IIoTset: A new comprehensive realistic cyber security dataset of IoT and IIoT applications for centralized and federated learning, IEEE Access 10 (2022) 40281–40306.

[4] R. Sommer, V. Paxson, Outside the closed world: On using machine learning for network intrusion detection, in: Proc. IEEE Symposium on Security and Privacy, 2010, pp. 305–316.

[5] B.A. Alahmadi, L. Axon, I. Martinovic, 99% false positives: A qualitative study of SOC analysts' perspectives on security alarms, in: Proc. 31st USENIX Security Symposium, 2022, pp. 2783–2800.

[6] V. Vovk, A. Gammerman, G. Shafer, Algorithmic Learning in a Random World, Springer, New York, 2005.

[7] A.N. Angelopoulos, S. Bates, Conformal prediction: A gentle introduction, Foundations and Trends in Machine Learning 16 (4) (2023) 494–591.

[8] R. Jordaney, K. Sharad, S.K. Dash, Z. Wang, D. Papini, I. Nouretdinov, L. Cavallaro, Transcend: Detecting concept drift in malware classification models, in: Proc. 26th USENIX Security Symposium, 2017, pp. 625–642.

[9] F. Barbero, F. Pendlebury, F. Pierazzi, L. Cavallaro, Transcending Transcend: Revisiting malware classification in the presence of concept drift, in: Proc. IEEE Symposium on Security and Privacy, 2022, pp. 805–823.

[10] Z. Li, Robust conformal intrusion detection via traffic-aware calibration and attack-orbit invariance, arXiv preprint arXiv:2609.19241, 2026.

[11] B. Althani, Class-conditional conformal prediction for reliable anomaly detection under extreme class imbalance, Machine Learning and Knowledge Extraction 8 (7) (2026) 190.

[12] T. Ding, A.N. Angelopoulos, S. Bates, M.I. Jordan, R.J. Tibshirani, Class-conditional conformal prediction with many classes, in: Advances in Neural Information Processing Systems 36 (NeurIPS), 2023.

[13] L. Oakden-Rayner, J. Dunnmon, G. Carneiro, C. Ré, Hidden stratification causes clinically meaningful failures in machine learning for medical imaging, in: Proc. ACM Conference on Health, Inference, and Learning (CHIL), 2020, pp. 151–159.

[14] T. Mortier, A. Javanmardi, Y. Sale, E. Hüllermeier, W. Waegeman, Conformal prediction in hierarchical classification, arXiv preprint arXiv:2501.19038, 2025.

[15] F. den Hengst, I. Blin, M. Mohammadi, S.I.H. Shah, T. Younesian, Hierarchical conformal classification, arXiv preprint arXiv:2508.13288, 2025.

[16] R.F. Barber, E.J. Candès, A. Ramdas, R.J. Tibshirani, The limits of distribution-free conditional predictive inference, Information and Inference: A Journal of the IMA 10 (2) (2021) 455–482.

[17] Y. Romano, R.F. Barber, C. Sabatti, E.J. Candès, With malice toward none: Assessing uncertainty via equalized coverage, Harvard Data Science Review 2 (2) (2020).

[18] D. Arp, E. Quiring, F. Pendlebury, A. Warnecke, F. Pierazzi, C. Wressnegger, L. Cavallaro, K. Rieck, Dos and don'ts of machine learning in computer security, in: Proc. 31st USENIX Security Symposium, 2022, pp. 3971–3988.

[19] F. Pendlebury, F. Pierazzi, R. Jordaney, J. Kinder, L. Cavallaro, TESSERACT: Eliminating experimental bias in malware classification across space and time, in: Proc. 28th USENIX Security Symposium, 2019, pp. 729–746.

[20] A. Eltaief, Confirmatory evaluation of compact feature subsets for IoT intrusion detection with data leakage controls on CICIoT2023 and replication on CICIoMT2024, Discover Internet of Things 6 (2026) 298. https://doi.org/10.1007/s43926-026-00582-6

[21] H.S. Qasim, Y. Lu, When near-perfect scores mislead: Acquisition-label aliasing, unseen-attack detection gaps and false-alarm costs in network and IoMT intrusion-detection benchmarks, Preprints.org (2026), https://doi.org/10.20944/preprints202612.0778.v1

[22] B. Aziz, E.H. Makiyah, U. Oragwu, Leakage-controlled attack classification with cyber kill chain stage mapping for IoT devices in SOHO environments, Electronics 15 (22) (2026) 5421. https://doi.org/10.3390/electronics15225421

[23] H.N. Noura, O. Salman, IoT-PRISM: CICIoT2023, CICIoMT2024 and CIC IIoT 2025 rebuilt from their packet captures, with sender-derived labels, leakage-controlled splits and flow features for intrusion detection, arXiv preprint arXiv:2612.10484, 2026.

[24] H. Papadopoulos, K. Proedrou, V. Vovk, A. Gammerman, Inductive confidence machines for regression, in: Proc. 13th European Conference on Machine Learning (ECML), Lecture Notes in Computer Science 2430, Springer, 2002, pp. 345–356.

[25] J. Lei, M. G'Sell, A. Rinaldo, R.J. Tibshirani, L. Wasserman, Distribution-free predictive inference for regression, Journal of the American Statistical Association 113 (523) (2018) 1094–1111.

[26] M. Sadinle, J. Lei, L. Wasserman, Least ambiguous set-valued classifiers with bounded error levels, Journal of the American Statistical Association 114 (525) (2019) 223–234.

[27] Y. Romano, M. Sesia, E.J. Candès, Classification with valid and adaptive coverage, in: Advances in Neural Information Processing Systems 33 (NeurIPS), 2020, pp. 3581–3591.

[28] Y. Shi, S. Ghosh, T. Belkhouja, J.R. Doppa, Y. Yan, Conformal prediction for class-wise coverage via augmented label rank calibration, in: Advances in Neural Information Processing Systems 37 (NeurIPS), 2024.

[29] C. Jung, G. Noarov, R. Ramalingam, A. Roth, Batch multivalid conformal prediction, in: Proc. International Conference on Learning Representations (ICLR), 2023.

[30] I. Gibbs, J.J. Cherian, E.J. Candès, Conformal prediction with conditional guarantees, Journal of the Royal Statistical Society Series B: Statistical Methodology (2025).

[31] K. Bairaktari, J. Wu, Z.S. Wu, Kandinsky conformal prediction: Beyond class- and covariate-conditional coverage, in: Proc. 42nd International Conference on Machine Learning (ICML), PMLR 267, 2025.

[32] G. Ke, Q. Meng, T. Finley, T. Wang, W. Chen, W. Ma, Q. Ye, T.-Y. Liu, LightGBM: A highly efficient gradient boosting decision tree, in: Advances in Neural Information Processing Systems 30 (NIPS), 2017, pp. 3146–3154.

[33] P. Geurts, D. Ernst, L. Wehenkel, Extremely randomized trees, Machine Learning 63 (1) (2006) 3–42.

[34] F. Pedregosa, G. Varoquaux, A. Gramfort, V. Michel, B. Thirion, O. Grisel, et al., Scikit-learn: Machine learning in Python, Journal of Machine Learning Research 12 (2011) 2825–2830.

[35] R.J. Tibshirani, R.F. Barber, E.J. Candès, A. Ramdas, Conformal prediction under covariate shift, in: Advances in Neural Information Processing Systems 32 (NeurIPS), 2019.

# Appendices

These appendices report the additional analyses referred to in the main text. Unless stated otherwise, the experimental protocol, notation and metrics are those of Section 5: coverage of the family-level prediction set, worst coverage over sub-types with at least $n_min = \lceil(1 - \alpha)/\alpha\rceil$ calibration samples, and the share of flows escalated (empty or multi-family prediction sets). Values are means over three classifiers (LightGBM, ExtraTrees, MLP) and three seeds, with test-side calibration (stratified random 20% of the test split).

# Appendix A. Results on the unmerged attack families

**Table A.1.** Main comparison on CICIoMT2024 (six families) and CICIoT2023 (eight families) without merging DDoS and DoS, at $\alpha = 0.05$ (LAC score). Brackets: range of classifier means. Escalation, empty and multi-family shares in %.

| Dataset | Method | Marginal coverage | Worst sub-type coverage | Sub-types < 0.90 | Escalation (%) | Empty (%) | Multi-family (%) |
| --- | --- | --- | --- | --- | --- | --- | --- |
| CICIoMT2024 | Marginal CP | 0.950 | 0.462 [0.35–0.54] | 6.4 | 45.9 | 0.0 | 45.9 |
| | Family-Mondrian CP | 0.950 | 0.185 [0.15–0.22] | 6.3 | 49.2 | 0.2 | 48.9 |
| | Clustered CP (family model) | 0.968 | 0.815 [0.71–0.88] | 2.1 | 55.6 | 0.0 | 55.6 |
| | Clustered CP (sub-type model) | 0.956 | 0.722 [0.60–0.79] | 2.8 | 73.3 | 0.1 | 73.2 |
| | Sub-type-model Mondrian CP | 0.955 | 0.947 [0.94–0.95] | 0.0 | 85.1 | 0.0 | 85.1 |
| | SubMax-CP without pooling | 0.977 | 0.938 [0.93–0.95] | 0.0 | 62.1 | 0.0 | 62.1 |
| | **SubMax-CP** | **0.977** | **0.938 [0.93–0.95]** | **0.0** | **62.1** | **0.0** | **62.1** |
| CICIoT2023 | Marginal CP | 0.951 | 0.271 [0.10–0.39] | 14.4 | 25.4 | 0.0 | 25.4 |
| | Family-Mondrian CP | 0.953 | 0.700 [0.54–0.81] | 3.9 | 28.3 | 0.4 | 27.9 |
| | Clustered CP (family model) | 0.976 | 0.885 [0.86–0.91] | 0.8 | 35.9 | 0.2 | 35.7 |
| | Clustered CP (sub-type model) | 0.962 | 0.503 [0.25–0.80] | 8.6 | 36.2 | 1.7 | 34.5 |
| | Sub-type-model Mondrian CP | 0.965 | 0.941 [0.94–0.95] | 0.0 | 100.0 | 0.0 | 100.0 |
| | SubMax-CP without pooling | 0.986 | 0.949 [0.95–0.95] | 0.0 | 100.0 | 0.0 | 100.0 |
| | **SubMax-CP** | **0.984** | **0.946 [0.94–0.95]** | **0.0** | **40.8** | **0.2** | **40.6** |

*Without merging, DDoS and DoS floods of the same protocol are largely indistinguishable once the IAT feature is removed (Section 5.2). Every method therefore escalates a large share of flood traffic as ambiguous between the two families; this is why the primary analysis merges the two families. The coverage conclusions are unchanged: family-level Mondrian CP leaves the worst sub-type at 0.185 (CICIoMT2024) and 0.700 (CICIoT2023), whereas SubMax-CP reaches 0.938 and 0.946.*

**Table A.2.** Share (%) of the 72 settings per dataset (3 classifiers × 2 scores × 4 $\alpha$ levels × 3 seeds) in which the worst sufficiently calibrated sub-type reaches $1 - \alpha - 0.01$, unmerged families.

| Method | CICIoMT2024 (6 families) | CICIoT2023 (8 families) |
| --- | --- | --- |
| Marginal CP | 12.5 | 30.6 |
| Family-Mondrian CP | 1.4 | 2.8 |
| Clustered CP (family model) | 18.1 | 29.2 |
| Clustered CP (sub-type model) | 2.8 | 11.1 |
| Sub-type-model Mondrian CP | 91.7 | 65.3 |
| SubMax-CP without pooling | 80.6 | 81.9 |
| **SubMax-CP** | **80.6** | **79.2** |

# Appendix B. Per-sub-type significance analysis

**Table B.1.** Share of (classifier, $\alpha$) settings, LAC score, in which at least one sufficiently calibrated sub-type is significantly below the target, i.e. its coverage (mean over three seeds) is below $1 - \alpha - 2 \cdot SE$ with $SE = \sqrt{(\alpha(1 - \alpha)/n_eval)}$ and $n_eval \approx 12 \cdot n_cal$ (three seeds × four evaluation samples per calibration sample). Main grouping (DDoS/DoS merged for the CIC datasets).

| Method | CICIoMT2024 | CICIoT2023 | Edge-IIoTset |
| --- | --- | --- | --- |
| Marginal CP | 100% | 100% | 100% |
| Family-Mondrian CP | 100% | 100% | 100% |
| Clustered CP (family model) | 92% | 100% | 75% |
| Clustered CP (sub-type model) | 100% | 92% | 100% |
| Sub-type-model Mondrian CP | 0% | 0% | 42% |
| SubMax-CP without pooling | 17% | 0% | 0% |
| **SubMax-CP** | **17%** | **0%** | **0%** |

*The only significant shortfalls of SubMax-CP are: Recon VulScan on CICIoMT2024 (LightGBM, $\alpha = 0.05$): 0.928 against a target of 0.95; Malformed Data on CICIoMT2024 (MLP, $\alpha = 0.1$): 0.889 against a target of 0.90. The standard error accounts only for the evaluation sample and not for the variability of the calibration sample, so the analysis is conservative.*

# Appendix C. Per-sub-type coverage on CICIoT2023

**Table C.1.** Coverage of the true family for each of the 34 CICIoT2023 sub-types at $\alpha = 0.05$ (LAC score, DDoS/DoS merged into one flood group; sub-types listed under their original family). n_cal: mean number of calibration samples; sub-types with $n_cal < 19$ are pooled within their family by SubMax-CP.

| Family | Sub-type | n_cal | Family-Mondrian CP | Clustered CP | SubMax-CP |
| --- | --- | --- | --- | --- | --- |
| Benign | BenignTraffic | 892 | 0.953 | 0.940 | 0.953 |
| BruteForce | DictionaryBruteForce | 59 | 0.979 | 0.944 | 0.979 |
| DDoS | DDoS-ACK_Fragmentation | 791 | 0.966 | 0.997 | 0.998 |
| DDoS | DDoS-HTTP_Flood | 135 | 0.505 | 0.995 | 0.996 |
| DDoS | DDoS-ICMP_Flood | 899 | 0.993 | 1.000 | 1.000 |
| DDoS | DDoS-ICMP_Fragmentation | 879 | 0.971 | 0.996 | 0.997 |
| DDoS | DDoS-PSHACK_Flood | 898 | 0.994 | 1.000 | 1.000 |
| DDoS | DDoS-RSTFINFlood | 898 | 0.996 | 1.000 | 1.000 |
| DDoS | DDoS-SYN_Flood | 898 | 0.962 | 1.000 | 1.000 |
| DDoS | DDoS-SlowLoris | 117 | 0.124 | 0.949 | 0.966 |
| DDoS | DDoS-SynonymousIP_Flood | 896 | 0.992 | 1.000 | 1.000 |
| DDoS | DDoS-TCP_Flood | 898 | 0.989 | 0.999 | 0.999 |
| DDoS | DDoS-UDP_Flood | 899 | 0.986 | 0.999 | 0.999 |
| DDoS | DDoS-UDP_Fragmentation | 790 | 0.904 | 0.996 | 0.997 |
| DoS | DoS-HTTP_Flood | 334 | 0.708 | 0.994 | 0.995 |
| DoS | DoS-SYN_Flood | 894 | 0.950 | 0.999 | 0.999 |
| DoS | DoS-TCP_Flood | 896 | 0.977 | 1.000 | 1.000 |
| DoS | DoS-UDP_Flood | 897 | 0.939 | 0.999 | 0.999 |
| Mirai | Mirai-greeth_flood | 891 | 0.986 | 0.989 | 0.989 |
| Mirai | Mirai-greip_flood | 888 | 0.973 | 0.981 | 0.979 |
| Mirai | Mirai-udpplain | 892 | 0.925 | 0.955 | 0.962 |
| Recon | Recon-HostDiscovery | 619 | 0.978 | 0.987 | 0.989 |
| Recon | Recon-OSScan | 460 | 0.911 | 0.949 | 0.958 |
| Recon | Recon-PingSweep | 10 | 0.960 | 0.977 | 0.989 |
| Recon | Recon-PortScan | 394 | 0.942 | 0.966 | 0.973 |
| Recon | VulnerabilityScan | 172 | 0.981 | 0.985 | 0.988 |
| Spoofing | DNS_Spoofing | 698 | 0.958 | 0.965 | 0.966 |
| Spoofing | MITM-ArpSpoofing | 809 | 0.952 | 0.959 | 0.959 |
| Web | Backdoor_Malware | 17 | 0.961 | 0.979 | 0.995 |
| Web | BrowserHijacking | 25 | 0.917 | 0.949 | 0.982 |

| Family | Sub-type | n_cal | Family-Mondrian CP | Clustered CP | SubMax-CP |
| --- | --- | --- | --- | --- | --- |
| Web | CommandInjection | 23 | 0.988 | 0.995 | 1.000 |
| Web | SqlInjection | 27 | 0.972 | 0.993 | 1.000 |
| Web | Uploading_Attack | 7 | 0.996 | 1.000 | 1.000 |
| Web | XSS | 20 | 0.999 | 1.000 | 1.000 |

# Appendix D. Time-ordered calibration on CICIoMT2024

Each CICIoMT2024 test row was assigned its capture time, decoded from the IAT capture clock (Section 5.2). Calibration samples were then drawn either at random (as in the main experiments) or from the chronologically earliest part of each sub-type’s test traffic, and evaluation used the remaining traffic. This analysis used LightGBM and an earlier feature configuration that excludes IAT, Drate, Srate and LLC but retains Number and Weight; $\alpha = 0.05$, three seeds (mean ± standard deviation).

**Table D.1.** CICIoMT2024 with DDoS/DoS merged, by calibration design. Worst group: lowest family-level coverage; worst sub-type: lowest coverage over sufficiently calibrated sub-types.

| Calibration design | Method | Coverage | Worst group | Worst sub-type | Sub-types < 0.90 | Escalation |
| --- | --- | --- | --- | --- | --- | --- |
| Random 20% per sub-type | Family-Mondrian CP | 0.9530 ± 0.0031 | 0.9486 ± 0.0024 | 0.1617 ± 0.0551 | 9.3333 ± 0.5774 | 0.0512 ± 0.0022 |
| Random 20% per sub-type | SubMax-CP | 0.9938 ± 0.0002 | 0.9504 ± 0.0015 | 0.9448 ± 0.0038 | 0.0000 ± 0.0000 | 0.0190 ± 0.0013 |
| Earliest 20% per sub-type | Family-Mondrian CP | 0.9354 ± 0.0052 | 0.8592 ± 0.0054 | 0.2811 ± 0.0664 | 9.6667 ± 1.1547 | 0.0596 ± 0.0055 |
| Earliest 20% per sub-type | SubMax-CP | 0.9901 ± 0.0004 | 0.8592 ± 0.0054 | 0.8592 ± 0.0054 | 1.3333 ± 0.5774 | 0.0175 ± 0.0009 |
| Earliest 10% (evaluate on last 50%) | Family-Mondrian CP | 0.9302 ± 0.0041 | 0.7770 ± 0.0060 | 0.2758 ± 0.0130 | 9.3333 ± 0.5774 | 0.0627 ± 0.0039 |
| Earliest 10% (evaluate on last 50%) | SubMax-CP | 0.9858 ± 0.0005 | 0.7770 ± 0.0060 | 0.7770 ± 0.0060 | 1.0000 ± 0.0000 | 0.0238 ± 0.0017 |
| Training-side data | Family-Mondrian CP | 0.9670 ± 0.0008 | 0.8525 ± 0.0047 | 0.0969 ± 0.0588 | 9.0000 ± 0.0000 | 0.0265 ± 0.0010 |
| Training-side data | SubMax-CP | 0.9825 ± 0.0011 | 0.8525 ± 0.0047 | 0.8493 ± 0.0071 | 5.3333 ± 0.5774 | 0.0195 ± 0.0002 |

*Weighted conformal prediction for covariate shift [35], with weights estimated from unlabelled test data and training-side calibration, reached a worst-family coverage of 0.8813 ± 0.0033 (LightGBM, six families, same feature configuration).*

**Table D.2.** Benign traffic in the CICIoMT2024 test split by local capture hour (Atlantic Daylight Time): error rate of the LightGBM classifier on benign flows and their coverage under family-level Mondrian CP, for random and time-ordered calibration. n: mean number of benign evaluation rows in that hour.

| Calibration | Hour | n | Benign error rate | Benign coverage |
| --- | --- | --- | --- | --- |
| Random 20% | 09:00 | 6121 | 1.6% | 0.991 |
| Random 20% | 10:00 | 5854 | 0.8% | 0.995 |
| Random 20% | 11:00 | 6088 | 0.8% | 0.995 |
| Random 20% | 12:00 | 6762 | 1.0% | 0.994 |
| Random 20% | 13:00 | 5261 | 33.4% | 0.745 |
| Earliest 20% | 09:00 | 134 | 0.0% | 1.000 |
| Earliest 20% | 10:00 | 7313 | 0.8% | 0.976 |
| Earliest 20% | 11:00 | 7599 | 0.8% | 0.976 |
| Earliest 20% | 12:00 | 8449 | 1.0% | 0.965 |
| Earliest 20% | 13:00 | 6590 | 33.4% | 0.456 |

*The benign error rate rises from at most 1.6% between 09:00 and 12:59 to 33.4% in the final capture hour, which breaks calibration on earlier data for every conformal method.*

# Appendix E. Withheld attack families (open-set behaviour)

**Table E.1.** One attack family withheld from training at a time (CICIoMT2024, six families, LightGBM trained on all features except IAT, family-level Mondrian CP at $\alpha = 0.05$). Escalated (CP): share of withheld-family flows with an empty or multi-family prediction set. Escalated (max-prob.): share of withheld-family flows whose maximum class probability falls below a threshold chosen so that known-family traffic is escalated at the same rate as under CP. Benign among non-escalated: among the withheld-family flows that received a single-family prediction set, the share assigned to the benign family. Known coverage and escalation refer to the families seen in training.

| Withheld family | Calibration | Flows | Escalated (CP) | Escalated (max-prob.) | Benign among non-escalated | Known coverage | Known escalation |
| --- | --- | --- | --- | --- | --- | --- | --- |
| Spoofing | Training-side | 1,395 | 35.5% | 14.1% | 19.9% | 0.930 | 42.4% |
| Spoofing | Test-side | 1,395 | 11.9% | 16.1% | 21.6% | 0.950 | 45.9% |
| Recon | Training-side | 18,631 | 34.1% | 52.0% | 44.8% | 0.928 | 42.6% |
| Recon | Test-side | 18,631 | 43.5% | 54.5% | 73.5% | 0.949 | 47.4% |
| MQTT | Training-side | 50,972 | 20.9% | 47.0% | 2.7% | 0.931 | 44.4% |
| MQTT | Test-side | 50,972 | 32.0% | 54.9% | 2.7% | 0.950 | 49.4% |

*Conformal triage is not an open-set detector: a large part of the traffic of a family that is absent from training is assigned to a known family without escalation. This motivates combining sub-type-level conformal triage with novelty detection (Section 8.2).*